\documentclass{article} 
\usepackage{iclr2027_conference,times}

\usepackage{amsmath,amsfonts,bm}

\def\eqref#1{equation~\ref{#1}}

\def\1{\bm{1}}

\DeclareMathAlphabet{\mathsfit}{\encodingdefault}{\sfdefault}{m}{sl}
\SetMathAlphabet{\mathsfit}{bold}{\encodingdefault}{\sfdefault}{bx}{n}

\usepackage{hyperref}
\usepackage{url}
\usepackage{booktabs}
\usepackage{graphicx}
\usepackage{subcaption}
\usepackage{enumitem}
\usepackage{tikz}
\usepackage{amssymb}
\usepackage{tabularx}
\usepackage{float}
\newcommand{\code}[1]{\texttt{\detokenize{#1}}}
\usetikzlibrary{fit,backgrounds,calc,arrows.meta,positioning}

\title{Dissecting PEFT-Based Continual Learning: From Expert Training to Inference}

\author{%
Eric N.~Coleman$^{1}$ \quad Julio Hurtado$^{2}$ \quad Vincenzo Lomonaco$^{1}$\\[0.4em]
$^{1}$LUISS Guido Carli, Rome, Italy\\
$^{2}$University of Warwick, Coventry, United Kingdom\\[0.35em]
{\small\texttt{ericnuertey.coleman@gmail.com}} \quad
{\small\texttt{julio.hurtado@warwick.ac.uk}}\\
{\small\texttt{vlomonaco@luiss.it}}%
}

\iclrfinalcopy
\begin{document}
\lefthyphenmin=2
\righthyphenmin=3
\maketitle

\begin{abstract}

In class-incremental learning, a model learns new classes one task at a
time and must recognize all previously learned classes without knowing
which task a test image belongs to. A common approach uses
parameter-efficient fine-tuning (PEFT) to train a lightweight module,
called an expert, for each task while keeping the pretrained network
frozen. Existing methods often differ in both how they train these
experts and how they use them to make predictions, making it difficult
to identify the source of performance gains. We investigate this
problem across four image benchmarks, each divided into 10 or 20 tasks.
We examine the choice of pretrained network, the classifier applied to
each expert's features, and the rules used to select experts and combine
their predictions. We find that the effectiveness of an inference rule
depends on the classifier. Our best configuration uses a ridge classifier
with \(10{,}000\) random features and combines the predictions of five
experts using Mahalanobis distance to determine their weights. It
achieves \(79.40\%\) mean accuracy across the eight settings,
outperforming regularized least squares on the original features by
\(1.47\) percentage points in matched runs. With the latter classifier,
the selected experts include the one trained on the correct task for
\(94\%\) of images on average. Yet most of the accuracy gap relative to
using the correct expert alone occurs on these same images. Changing
how predictions are made improves accuracy in 19 of 24 settings across
EASE, InfLoRA, and HiDe-LoRA, but in only two of eight for GLAM.
These findings highlight the importance of evaluating how experts are
used at inference separately from how they are trained.
\end{abstract}

\section{Introduction}
\label{sec:introduction}

Many class-incremental learning (CIL) methods adapt a pretrained network through prompts, adapters, or low-rank updates \citep{COLEMAN2026134502}. These parameter-efficient fine-tuning (PEFT) methods differ in how they learn, share, and retain task-specific parameters \citep{wang2022learning,wang2022dualprompt,smith2023coda,wang2023hideprompt,liang2024inflora,zhou2024ease,wu2025sdlora,he2025cllora,testa2025glam}.

An expert-based learner must also predict without knowing the task of a test image. A \emph{backbone} determines the starting representation. A \emph{classification head} maps expert features to scores over the observed classes. A \emph{routing signal} ranks experts for a given input, and a \emph{combiner} turns their outputs into one prediction. When two systems differ in several of these choices, their accuracy gap alone cannot identify the contribution of expert training.

Consider 20-task CUB-200. With their native readouts, InfLoRA and EASE achieve \(71.76\%\) and \(86.68\%\), respectively. Keeping InfLoRA's learned backbone and fitting a shared least-squares head raises its accuracy to \(86.23\%\), within \(0.45\) points of EASE (Tables~\ref{tab:master_results} and~\ref{tab:transfer_deltas}). The same intervention need not help another representation. A sequentially fitted least-squares head reduces GLAM's accuracy on this stream (Appendix~\ref{app:glam_readout}).

We train one low-rank adaptation (LoRA) expert per task on that task's data alone and then freeze it. We vary the head and inference rule on the same experts, examine the backbone separately, and test whether the findings extend to other training methods. Across the four ten-task benchmarks, the accuracy range across heads and rules spans \(19.4\) to \(38.4\) accuracy points (Figure~\ref{fig:head_rule_interaction}). The size of this range depends on which classifiers are included. We therefore repeat the variance analysis after excluding the task-masked classifier. We also test whether the ranking of two analytical heads changes when we expand the random projection and tune regularization on held-out data.

\noindent\textbf{Contributions.}\nopagebreak[4]
\begin{itemize}[leftmargin=*,itemsep=0pt,topsep=1pt]
\item We compare classification heads, routing signals, and combiners on fixed expert representations (Section~\ref{sec:component_view}).
\item We measure how head and rule interact and test the sensitivity of the head ranking to the random-feature configuration (Sections~\ref{sec:results_master} and~\ref{sec:results_components}).
\item We measure how much of the gap to oracle inference remains when the true expert is retrieved. We also evaluate 18 readout configurations on independent LoRA experts and EASE adapters (Sections~\ref{sec:results_routing} and~\ref{sec:results_transfer}).
\item We quantify the trade-off between accuracy and the number of backbone passes per image and give reporting recommendations (Sections~\ref{sec:results_efficiency} and~\ref{sec:discussion}).

\end{itemize}

\section{Related Work}
\label{sec:related_work}

\paragraph{PEFT-based continual learning.}
Pretrained models have shifted CIL toward adapting a largely frozen representation \citep{wu2022classincremental,COLEMAN2026134502}. L2P, DualPrompt, and CODA-Prompt use different strategies for learning and selecting prompts \citep{wang2022learning,wang2022dualprompt,smith2023coda}. HiDe-Prompt decomposes task and class prediction, while Consistent Prompting studies inconsistencies in prompt selection and classification \citep{wang2023hideprompt,gao2024consistent}. EASE expands the representation through task-specific adapters, InfLoRA constrains low-rank updates to reduce interference, and HiDe-LoRA applies hierarchical decomposition to LoRA experts \citep{zhou2024ease,liang2024inflora,wang2023hideprompt}. SD-LoRA, CL-LoRA, and GLAM address the scalability, sharing, or merging of accumulated updates \citep{wu2025sdlora,he2025cllora,testa2025glam}. We examine how classifier and inference choices affect comparisons between such methods.

\paragraph{Simple baselines and reality checks.}
SimpleCIL classifies frozen features with prototypes, APER combines frozen and adapted representations, RanPAC uses random projections with an analytical ridge classifier, FeCAM models class-conditional distributions, and SLCA aligns the classifier \citep{zhou2024revisiting,mcdonnell2023ranpac,goswami2023fecam,zhang2023slca}. \citet{feillet2025reality} ask how much exemplar-free methods gain over their pretrained starting point. We examine how the readout interacts with routing and composition when several task-specific representations are available.

\paragraph{Expert composition and model merging.}
Expert-based methods can select an expert, combine predictions, or merge the experts' parameters. Prior work studies weight averaging, task arithmetic, sign alignment, and sparsification \citep{wortsman2022modelsoups,ilharco2023taskarithmetic,yadav2023ties,yu2024dare,davari2024breadcrumbs}. In task-agnostic inference, the features of a merged model must still support classification over all observed classes. We therefore evaluate each merging rule with several heads.

\section{Anatomy of a PEFT-Based Continual Learner}
\label{sec:component_view}

We distinguish four components of an expert-based CIL system. The backbone and shared classification head determine the scores produced by each expert. The routing signal and combiner together define the inference policy. In the head--rule experiments, each configuration uses the same backbone and experts within a run.

\subsection{Problem Definition and Fixed Expert Protocol}
\label{sec:problem_definition}

At task \(t\in\{1,\ldots,T\}\), the learner receives \(\mathcal{D}_t=\{(x_i,y_i)\}_{i=1}^{n_t}\) with labels in \(\mathcal{C}_t\), where class sets are disjoint, \(\mathcal{C}_t\cap\mathcal{C}_{t'}=\varnothing\) for \(t\neq t'\), and \(\mathcal{C}_{1:t}=\bigcup_{j\le t}\mathcal{C}_j\). Past raw examples are unavailable and task identity is unknown at test time, so predictions range over all of \(\mathcal{C}_{1:t}\).

Let \(f(\cdot\,;\theta_0)\) be a pretrained backbone with frozen parameters \(\theta_0\). For each task we train a LoRA update \(\Delta W_t\) on \(\mathcal{D}_t\) alone, using a temporary task-local classifier that is discarded afterwards, and then freeze \(\Delta W_t\) as the task expert. For a test sample \(x\), expert \(j\) yields a representation and class scores
\begin{equation}
h_j(x)=f(x;\theta_0+\Delta W_j),
\qquad
s_j(x)=g\bigl(h_j(x)\bigr),
\quad j\in\{1,\ldots,t\},
\label{eq:expert_pipeline}
\end{equation}
where \(g\) is the shared head. Oracle inference uses the expert for the true task but still predicts over all observed classes. The gap to task-agnostic inference measures the effect of replacing this expert choice with a routing and combination rule at a fixed head.

\subsection{Backbone and Classification Head}
\label{sec:readout_head}

\paragraph{Backbone.} The backbone fixes the representation from which each expert starts. We compare three pretrained backbones at the same resolution and use one backbone for the head--rule analysis.

\paragraph{Head.} After task \(t\), we update \(g\) using features extracted through \(\Delta W_t\) on \(\mathcal{D}_t\). Of the five heads in Table~\ref{tab:heads}, NCM and the two analytical heads retain statistics. The \texttt{linear} comparator stores features for replay. We include \texttt{linmask} to examine the effect of restricting the training loss to current-task classes. For \texttt{ridge} and \texttt{lstsq}, we accumulate sufficient statistics and solve
\begin{equation}
\Theta=
\left(\sum_{t}H_t^\top H_t+\lambda I\right)^{-1}
\left(\sum_{t}H_t^\top Y_t\right),
\label{eq:analytic_head}
\end{equation}
where \(Y_t\) contains one-hot targets. For \texttt{lstsq}, \(H_t\) contains the original expert features. For \texttt{ridge}, it contains their projection through a fixed Gaussian matrix followed by ReLU, as in RanPAC. Both solutions equal a joint fit on the corresponding feature matrices without retaining those matrices.

\begin{table*}[t]
\centering
\caption{Classification heads in the main grid. The two analytical heads differ in the features used in Equation~\ref{eq:analytic_head}.}
\label{tab:heads}
\small
\renewcommand{\arraystretch}{1.05}
\setlength{\tabcolsep}{5pt}
\begin{tabularx}{\textwidth}{@{}l l X@{}}
\toprule
\textbf{Head} & \textbf{Stored information} & \textbf{Prediction rule} \\
\midrule
NCM & Running class centroids & Chooses the centroid with highest cosine similarity. \\
\texttt{ridge} & Gram and cross-covariance & Fits regularized least squares on fixed random ReLU features. \\
\texttt{lstsq} & Gram and cross-covariance & Fits regularized least squares on original expert features. \\
\texttt{linear} & Stored features, all classes & Trains a linear classifier by SGD with feature replay. \\
\texttt{linmask} & Classifier parameters only & Restricts cross-entropy to current-task classes without replay. \\
\bottomrule
\end{tabularx}
\end{table*}

\subsection{Routing Signals and Combiners}
\label{sec:inference_policy}

\paragraph{Routing signal.} Table~\ref{tab:routing_signals} defines two scores. Predictive entropy depends on the head, whereas Mahalanobis distance measures proximity to each expert's training distribution. For Mahalanobis ensembling we standardize these distances across experts for each image. Denoting the resulting routing score by \(r_j(x)\), we select and weight experts by
\begin{equation}
\mathcal{I}_k(x)=\operatorname*{arg\,topk}_{j}\bigl[-r_j(x)\bigr],
\qquad
w_j(x)=
\frac{\exp(-r_j(x)/\tau)}
{\sum_{\ell\in\mathcal{I}_k(x)}\exp(-r_\ell(x)/\tau)},
\label{eq:routing_and_weights}
\end{equation}
where \(\tau>0\) controls how much weight falls on the highest-ranked experts.

\begin{table*}[t]
\centering
\caption{Routing signals used to estimate expert relevance. Here
\(p_j=\operatorname{softmax}(s_j)\) and \(h_j\) is the feature produced by
expert \(j\). Lower scores indicate higher relevance.}
\label{tab:routing_signals}
\small
\renewcommand{\arraystretch}{1.1}
\setlength{\tabcolsep}{5pt}
\begin{tabularx}{\textwidth}{@{}l l X@{}}
\toprule
\textbf{Signal} & \textbf{Score} & \textbf{Interpretation} \\
\midrule
Entropy &
\(\displaystyle
r_j^{\mathrm{ent}}(x)=
-\sum_{c}p_{j,c}(x)\log p_{j,c}(x)\) &
Low entropy indicates confidence, even for an incorrect prediction. \\

Mahalanobis &
\(\displaystyle
r_j^{\mathrm{maha}}(x)=
\min_{c\in\mathcal{C}_j}
(h_j-\mu_{j,c})^\top\Lambda_j(h_j-\mu_{j,c})\) &
Distance to expert \(j\)'s training distribution, from stored class means and a
regularized precision matrix. \\
\bottomrule
\end{tabularx}
\end{table*}

\paragraph{Combiner.} Table~\ref{tab:combiners} defines the prediction rules. In the main grid, \texttt{select}, \texttt{ens}, \texttt{ens\_p}, and \texttt{merge} use entropy for selection, logit ensembling, probability ensembling, and parameter merging, respectively. The \texttt{vote} rule counts class predictions across experts. The Mahalanobis rules perform selection (\texttt{maha\_s}) or distance-weighted logit ensembling (\texttt{maha\_e}).

\begin{table*}[t]
\centering
\caption{Inference strategies evaluated in this work. Here
\(j^\star=\arg\min_j r_j(x)\), \(p_j=\operatorname{softmax}(s_j)\),
\(\theta(x)=\theta_0+\sum_j w_j(x)\Delta W_j\). Here \(t(x)\) is the true task. In top-\(k\) rules the sums run over \(\mathcal{I}_k(x)\). The \texttt{maha\_e} rule applies the logit ensemble with weights from standardized Mahalanobis distances.}
\label{tab:combiners}
\small
\renewcommand{\arraystretch}{1.1}
\setlength{\tabcolsep}{5pt}
\begin{tabularx}{\textwidth}{@{}l l X@{}}
\toprule
\textbf{Strategy} & \textbf{Prediction} & \textbf{Interpretation} \\
\midrule
Oracle &
\(\arg\max_c s_{t(x),c}(x)\) &
Expert and head quality, free of routing error. \\

Selection &
\(\arg\max_c s_{j^\star,c}(x)\) &
Uses a single expert's class prediction. \\

Logit ensemble &
\(\arg\max_c \sum_j w_j(x)s_{j,c}(x)\) &
Combines raw scores, so it remains sensitive to logit scale. \\

Prob. ensemble &
\(\arg\max_c \sum_j w_j(x)p_{j,c}(x)\) &
Combines class probabilities after applying softmax to each expert's logits. \\

Voting &
\(\operatorname{mode}_j[\arg\max_c s_{j,c}(x)]\) &
Counts class votes and uses softmax mass to break ties. \\

Param. merging &
\(\arg\max_c g_c(f(x;\theta(x)))\) &
Combines parameter updates before feature extraction. \\

\bottomrule
\end{tabularx}
\end{table*}

\section{Experimental Setup}
\label{sec:experimental_setup}

\paragraph{Benchmarks and protocol.}
For CIFAR-100, CUB-200, ImageNet-R, and ImageNet-A, we construct streams of 10 or 20 disjoint tasks with equal numbers of classes. We use three runs per setting. Only the oracle has access to task identity at test time.

\begin{table*}[t]
\centering
\caption{Summary of the controlled component analyses.}
\label{tab:experimental_design}
\small
\setlength{\tabcolsep}{5pt}
\begin{tabularx}{\textwidth}{@{}l l X@{}}
\toprule
\textbf{Analysis} & \textbf{Varied component} & \textbf{Fixed configuration and scope} \\
\midrule
Backbone & ViT, CLIP, DINOv2 & \texttt{lstsq} with \texttt{maha\_e} at 224 pixels \\
Head--rule & Five heads \(\times\) seven rules & Fixed experts, \(k=5\) for top-\(k\) rules \\
Capacity & Projection and regularization & Separate matched runs with \(k=5\) \\
Head--merging & Four heads \(\times\) eight operators & Fixed set of experts at \(T=10\) \\
Routing & Expert retrieval and weighting & Candidate sets at \(k=3\), gap analysis at \(k=5\) \\
Transfer & Head and inference rule & EASE, InfLoRA, HiDe-LoRA, GLAM \\
Efficiency & Method and pass budget & Timing on ImageNet-R, pass counts on all four datasets \\
\bottomrule
\end{tabularx}
\end{table*}

\paragraph{Component analyses.}
We cross five heads with seven rules on the same experts within each run (Table~\ref{tab:experimental_design}). The backbone is an ImageNet-21K pretrained ViT-B/16. The grid uses \(k=5\) for top-\(k\) rules, \(\tau=1\), \(\lambda=100\), and covariance shrinkage \(0.5\). The \texttt{ridge} head uses \(1{,}000\) random features (\texttt{ridge-1k}). Appendix~\ref{app:parameter_merging} evaluates parameter merging at \(T=10\).

\paragraph{Validation and classifier capacity.}
In a separate study, we reserve \(10\%\) of each class's training images before fitting experts or heads. We use mean validation accuracy over all eight settings and three seeds to evaluate the head, rule, \(k\), \(\tau\), regularization, and shrinkage. We also consider \texttt{ridge-10k}, with \(10{,}000\) random features (Appendix~\ref{app:eval_protocol}).

\paragraph{Routing and transfer.}
The routing stress test varies the candidate set under entropy-weighted probability ensembling, with \(k=3\) for restricted sets. Separately, we partition the gap to the oracle according to whether the true expert is selected. In transfer experiments we retain each method's representations. For EASE and HiDe-LoRA we fit a shared \texttt{lstsq} head and ensemble probabilities. EASE uses each class's own adapter for fitting and all adapters at inference. For InfLoRA and GLAM we accumulate statistics once per class using the model at arrival. Testing on the final model includes any feature drift. We never revisit earlier images in these comparisons.

\paragraph{Metrics.}
We average final accuracy over the eight settings with equal weight. We fit fixed effects for dataset, stream length, head, rule, and the head--rule interaction. Appendix~\ref{app:factorial} reports variance shares and pairwise Spearman correlations of rankings.

\section{Results}
\label{sec:results}

\subsection{Comparing Readouts and Baselines}
\label{sec:results_master}

\begin{table*}[t]
\centering
\caption{Final accuracy (\%) with ImageNet-21K ViT-B/16. Both panels use \(k=5\) for our top-\(k\) rules. Our readouts share experts within each panel. The panels use different expert runs. In B, \texttt{ridge} uses \(1{,}000\) features. Bold marks each column's highest mean within a panel.}
\label{tab:master_results}
\setlength{\tabcolsep}{3pt}
\renewcommand{\arraystretch}{1.08}
\resizebox{\textwidth}{!}{%
\begin{tabular}{l cc cc cc cc c}
\toprule
& \multicolumn{2}{c}{CIFAR-100}
& \multicolumn{2}{c}{CUB-200}
& \multicolumn{2}{c}{ImageNet-R}
& \multicolumn{2}{c}{ImageNet-A}
& \multicolumn{1}{c}{Overall} \\
\cmidrule(lr){2-3}\cmidrule(lr){4-5}
\cmidrule(lr){6-7}\cmidrule(lr){8-9}\cmidrule(lr){10-10}
Method & \(T=10\) & \(T=20\) & \(T=10\) & \(T=20\)
       & \(T=10\) & \(T=20\) & \(T=10\) & \(T=20\) & Avg. (\%) \\
\midrule
\multicolumn{10}{l}{\textbf{A. Matched analytical heads} \quad Mahalanobis-weighted logits, mean \(\pm\) standard deviation over three runs} \\
\addlinespace[2pt]
\code{ridge-1k+maha_e} & \(90.67{\pm}0.16\) & \(89.41{\pm}0.13\) & \(85.44{\pm}0.09\) & \(83.83{\pm}0.23\) & \(77.72{\pm}0.32\) & \(75.67{\pm}0.24\) & \(56.38{\pm}0.57\) & \(52.92{\pm}0.50\) & 76.50 \\
\code{lstsq+maha_e} & \(91.24{\pm}0.17\) & \(\mathbf{90.05{\pm}0.08}\) & \(85.94{\pm}0.09\) & \(84.36{\pm}0.27\) & \(78.80{\pm}0.17\) & \(76.56{\pm}0.26\) & \(60.12{\pm}0.42\) & \(56.32{\pm}0.79\) & 77.92 \\
\code{ridge-10k+maha_e} & \(\mathbf{91.27{\pm}0.17}\) & \(89.74{\pm}0.10\) & \(\mathbf{87.22{\pm}0.07}\) & \(\mathbf{85.59{\pm}0.50}\) & \(\mathbf{80.67{\pm}0.21}\) & \(\mathbf{78.60{\pm}0.27}\) & \(\mathbf{62.70{\pm}0.41}\) & \(\mathbf{59.38{\pm}0.18}\) & \textbf{79.40} \\
\midrule
\multicolumn{10}{l}{\textbf{B. Original benchmark comparison} \quad Mean \(\pm\) standard deviation over three runs} \\
\addlinespace[2pt]
L2P
& \(83.38{\pm}0.59\) & \(80.10{\pm}0.84\)
& \(68.24{\pm}0.48\) & \(63.93{\pm}1.86\)
& \(71.29{\pm}0.35\) & \(68.11{\pm}1.07\)
& \(42.95{\pm}1.38\) & \(37.73{\pm}0.34\) & 64.47 \\

DualPrompt
& \(84.39{\pm}0.56\) & \(79.76{\pm}0.66\)
& \(74.37{\pm}0.71\) & \(70.70{\pm}1.30\)
& \(65.82{\pm}0.20\) & \(61.58{\pm}0.37\)
& \(40.34{\pm}0.47\) & \(35.53{\pm}0.72\) & 64.06 \\

EASE
& \(88.04{\pm}0.56\) & \(85.68{\pm}0.43\)
& \(86.40{\pm}0.11\) & \(86.68{\pm}0.08\)
& \(75.94{\pm}0.36\) & \(73.96{\pm}0.20\)
& \(56.10{\pm}0.88\) & \(45.48{\pm}1.76\) & 74.79 \\

InfLoRA
& \(86.09{\pm}1.06\) & \(82.28{\pm}0.81\)
& \(80.98{\pm}0.63\) & \(71.76{\pm}0.81\)
& \(74.47{\pm}0.41\) & \(70.76{\pm}0.83\)
& \(48.59{\pm}0.38\) & \(41.83{\pm}0.91\) & 69.60 \\

HiDe-LoRA
& \(87.96{\pm}0.80\) & \(85.60{\pm}0.33\)
& \(85.86{\pm}0.15\) & \(86.21{\pm}0.34\)
& \(75.04{\pm}0.36\) & \(73.71{\pm}0.20\)
& \(46.05{\pm}0.17\) & \(44.87{\pm}0.57\) & 73.16 \\

SD-LoRA
& \(85.33{\pm}0.44\) & \(82.85{\pm}0.40\)
& \(70.11{\pm}0.12\) & \(63.44{\pm}2.06\)
& \(76.17{\pm}0.70\) & \(\mathbf{76.76{\pm}0.28}\)
& \(56.70{\pm}1.39\) & \(52.89{\pm}1.98\) & 70.53 \\

CL-LoRA
& \(86.43{\pm}0.11\) & \(84.84{\pm}0.32\)
& \(78.97{\pm}0.62\) & \(68.47{\pm}1.31\)
& \(\mathbf{79.58{\pm}0.34}\) & \(76.69{\pm}0.34\)
& \(57.94{\pm}1.04\) & \(50.13{\pm}0.70\) & 72.88 \\

SimpleCIL
& \(81.28{\pm}0.00\) & \(81.28{\pm}0.00\)
& \(86.78{\pm}0.00\) & \(86.78{\pm}0.00\)
& \(54.44{\pm}0.00\) & \(54.44{\pm}0.00\)
& \(48.92{\pm}0.00\) & \(48.92{\pm}0.00\) & 67.86 \\

APER-Adapter
& \(87.16{\pm}0.55\) & \(84.57{\pm}1.09\)
& \(86.81{\pm}0.05\) & \(86.82{\pm}0.02\)
& \(64.69{\pm}1.46\) & \(56.31{\pm}0.84\)
& \(49.15{\pm}0.11\) & \(49.01{\pm}0.06\) & 70.57 \\

RanPAC
& \(\mathbf{91.47{\pm}0.20}\) & \(89.98{\pm}0.47\)
& \(\mathbf{89.01{\pm}0.23}\) & \(\mathbf{88.22{\pm}0.51}\)
& \(75.86{\pm}0.92\) & \(71.02{\pm}0.38\)
& \(54.92{\pm}0.42\) & \(54.56{\pm}0.19\) & 76.88 \\

FeCAM
& \(88.70{\pm}0.40\) & \(86.23{\pm}1.18\)
& \(88.27{\pm}0.02\) & \(88.07{\pm}0.01\)
& \(69.16{\pm}1.31\) & \(58.02{\pm}1.66\)
& \(46.32{\pm}0.31\) & \(45.71{\pm}0.08\) & 71.31 \\

GLAM
& \(86.77{\pm}0.22\) & \(87.43{\pm}0.50\)
& \(77.18{\pm}0.82\) & \(75.67{\pm}1.39\)
& \(75.02{\pm}0.62\) & \(73.78{\pm}0.18\)
& \(56.81{\pm}0.09\) & \(\mathbf{57.99{\pm}0.02}\) & 73.83 \\
\midrule
\textbf{Ours: \texttt{lstsq+maha\_e}}
& \(91.39{\pm}0.09\) & \(\mathbf{90.07{\pm}0.45}\)
& \(86.04{\pm}0.35\) & \(83.89{\pm}0.23\)
& \(78.66{\pm}0.08\) & \(76.22{\pm}0.26\)
& \(\mathbf{61.26{\pm}0.55}\) & \(57.44{\pm}0.24\) & \(\mathbf{78.12}\) \\

Ours: \texttt{lstsq+ens\_p}
& \(90.74{\pm}0.14\) & \(89.28{\pm}0.27\)
& \(84.43{\pm}0.16\) & \(81.67{\pm}0.26\)
& \(77.32{\pm}0.18\) & \(74.55{\pm}0.15\)
& \(59.40{\pm}0.28\) & \(55.60{\pm}0.52\) & 76.62 \\

Ours: \texttt{ridge+maha\_e}
& \(90.90{\pm}0.13\) & \(89.43{\pm}0.37\)
& \(85.64{\pm}0.32\) & \(83.15{\pm}0.16\)
& \(77.82{\pm}0.48\) & \(75.21{\pm}0.24\)
& \(57.29{\pm}0.49\) & \(53.89{\pm}0.43\) & 76.67 \\

Ours: \texttt{ridge+ens\_p}
& \(89.81{\pm}0.12\) & \(87.82{\pm}0.11\)
& \(84.35{\pm}0.23\) & \(81.23{\pm}0.06\)
& \(75.52{\pm}0.16\) & \(72.53{\pm}0.37\)
& \(54.03{\pm}0.47\) & \(50.97{\pm}0.73\) & 74.53 \\

Ours: \texttt{lstsq+ens}
& \(90.68{\pm}0.20\) & \(89.00{\pm}0.28\)
& \(84.37{\pm}0.16\) & \(81.58{\pm}0.35\)
& \(77.28{\pm}0.19\) & \(74.53{\pm}0.22\)
& \(59.13{\pm}0.21\) & \(55.64{\pm}0.53\) & 76.53 \\
\bottomrule
\end{tabular}%
}
\end{table*}

The highest mean accuracy in Table~\ref{tab:master_results} is \(79.40\%\) for \texttt{ridge-10k+maha\_e}. This configuration uses \(10{,}000\) random features and combines the logits of the five experts with the lowest Mahalanobis distances. We distinguish the effect of the head on matched LoRA experts (panel A) from the comparison with established methods (panel B).

\paragraph{Matched analytical heads.}
On the same experts, \texttt{lstsq} averages \(77.92\%\) and \texttt{ridge-1k} averages \(76.50\%\). The larger ridge head outperforms \texttt{lstsq} in 20 of 24 comparisons matched by seed and setting, with a mean gain of \(1.47\) points and a \(95\%\) confidence interval (CI) of \([1.01,1.94]\). The two ridge configurations differ by \(2.9\) points and vary in both projection dimension and regularization. Table~\ref{tab:capacity} lists these runs and gives means for both ensemble rules.

\paragraph{Original benchmark comparison.}
In panel B, \texttt{lstsq+maha\_e} averages \(78.12\%\) and RanPAC averages \(76.88\%\). The gain is \(1.24\) points (unpaired bootstrap \(95\%\) CI \([1.01,1.47]\) over eight fixed settings). The methods differ by less than \(0.1\) points on CIFAR-100. RanPAC leads on CUB-200, while the independent experts lead on ImageNet-R and ImageNet-A. Tables~\ref{tab:ranpac_runs} and~\ref{tab:additional} give run-level results and additional baselines.

\paragraph{Readout choices in the original grid.}
With \texttt{lstsq} fixed, switching from entropy-weighted probabilities to Mahalanobis-weighted logits improves all 24 pairs by \(1.50\) points on average. This changes both the routing signal and the combiner. With \texttt{maha\_e} fixed, \texttt{lstsq} leads \texttt{ridge-1k} by \(1.45\) points (Appendix~\ref{app:ensemble_comparison}).

\subsection{Backbone Rankings Vary Across Benchmarks}
\label{sec:results_backbone}

\begin{figure*}[t]
    \centering
    \includegraphics[width=0.92\textwidth]{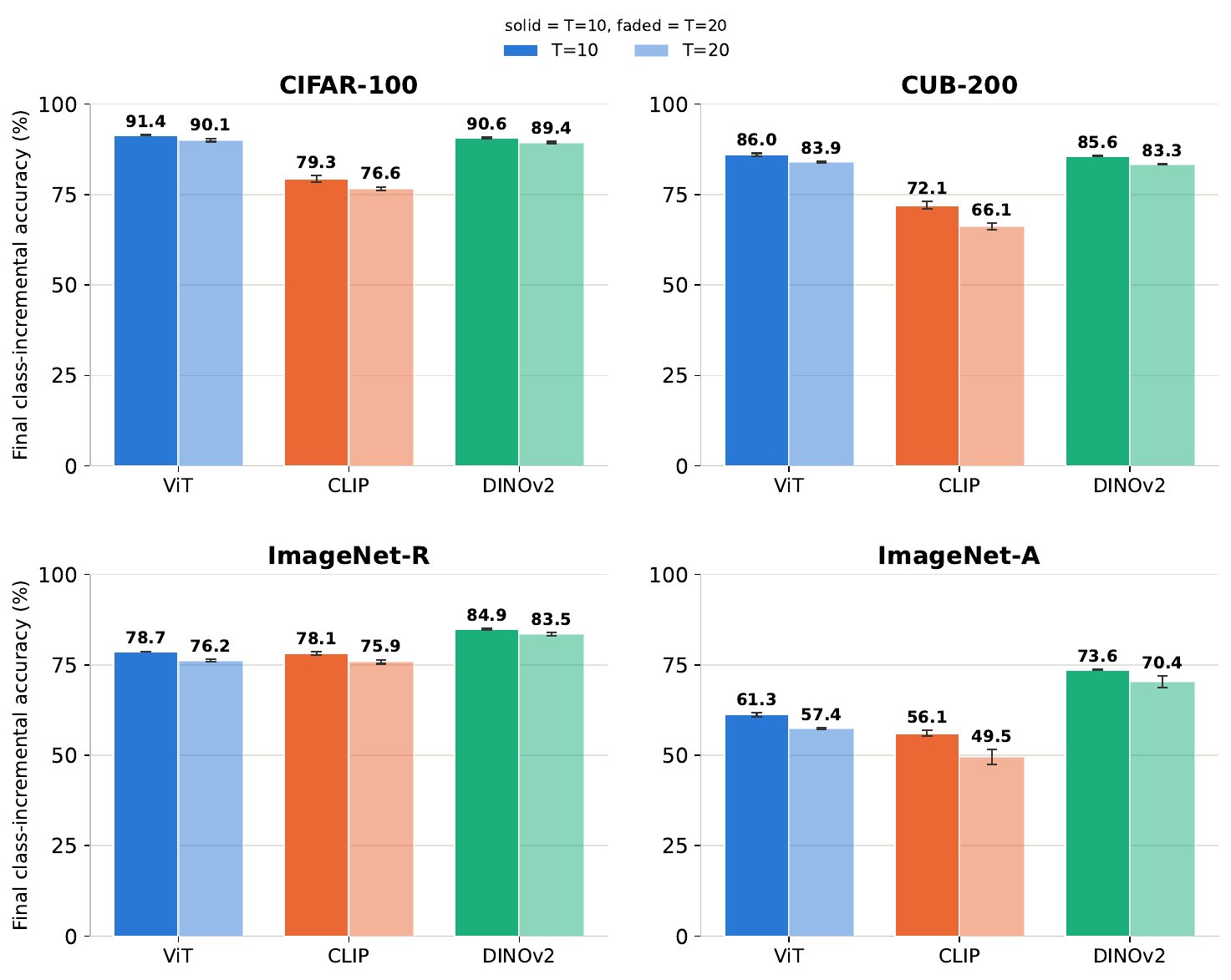}
    \caption{Backbone comparison on all four benchmarks. We fix the
    \texttt{lstsq} head and \texttt{maha\_e} inference rule and evaluate ViT,
    CLIP, and DINOv2 at 224-pixel resolution. Solid and faded bars report
    \(T=10\) and \(T=20\), respectively. Values are means over three runs and
    error bars show standard deviation.}
    \label{fig:backbone_comparison}
\end{figure*}

At \(T=10\), DINOv2 exceeds the ImageNet-21K ViT by \(6.2\) points on ImageNet-R and \(12.3\) points on ImageNet-A under the same head and rule (Figure~\ref{fig:backbone_comparison}). ViT performs slightly better on CIFAR-100 and CUB-200. The comparison fixes resolution while varying both architecture and pretraining. This benchmark dependence motivates using a common backbone in Table~\ref{tab:master_results}.

\subsection{How Heads and Inference Rules Interact}
\label{sec:results_components}

\begin{figure*}[t]
    \centering
    \includegraphics[width=0.88\textwidth]{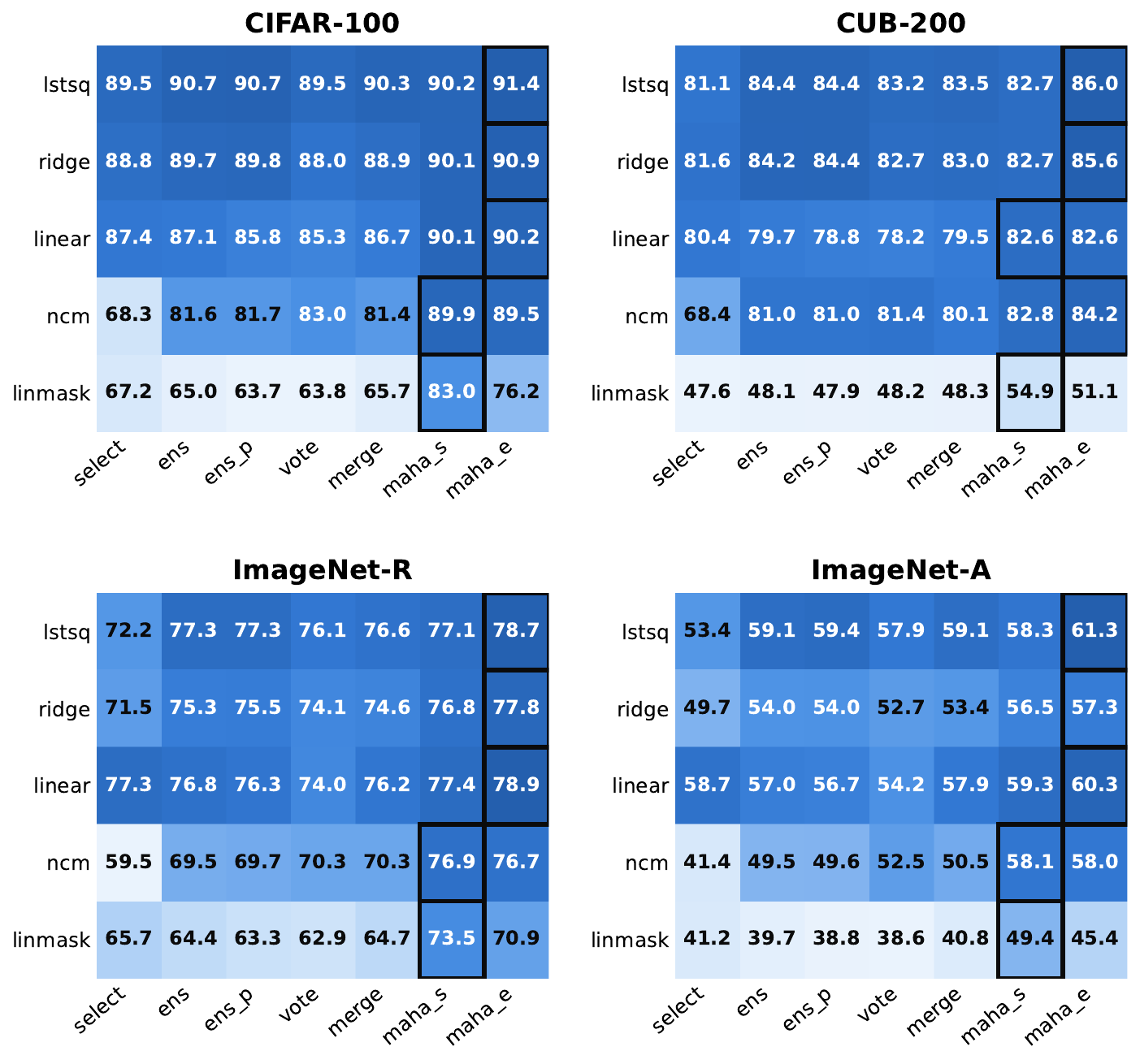}

    \caption{Interaction between the classification head and inference rule for 10 tasks over 3 separate runs. Outlined cells indicate the strongest inference rule for each head.}
    \label{fig:head_rule_interaction}
\end{figure*}

At \(T=10\), the range across head--rule pairs is \(27.7\) points on CIFAR-100, \(38.4\) on CUB-200, \(19.4\) on ImageNet-R, and \(22.7\) on ImageNet-A (Figure~\ref{fig:head_rule_interaction}). The range exceeds that of the twelve baselines in Table~\ref{tab:master_results} on three benchmarks. The grid includes a task-masked classifier, so the range depends on which heads are considered.

For example, NCM with entropy selection reaches \(68.3\%\) on CIFAR-100 and \(41.4\%\) on ImageNet-A. With the same experts, Mahalanobis selection raises these values to \(89.9\%\) and \(58.1\%\). For \texttt{lstsq}, Mahalanobis ensembling performs best on each of the four ten-task benchmarks.

After accounting for dataset and stream length, the head explains \(68.8\%\) of the remaining variation in the full grid. Removing \texttt{linmask} reduces this share to \(34.3\%\), while the rule and interaction shares rise from \(6.7\%\) to \(23.9\%\) and from \(5.9\%\) to \(21.8\%\), respectively. The three terms together account for \(81.4\%\) with \texttt{linmask} and \(80.0\%\) without it (Appendix~\ref{app:factorial}). Thus the head's individual share is sensitive to the grid, while the combined contribution stays close to \(80\%\).

At \(T=10\), without revisiting earlier training images, linear merging
achieves the highest mean accuracy for all four heads, with DARE within
\(0.1\) percentage points. With \texttt{lstsq}, linear merging averages
\(78.38\%\), trailing RanPAC on CIFAR-100 and CUB-200 while outperforming
it on ImageNet-R and ImageNet-A. Appendix~\ref{app:parameter_merging}
compares results with and without image replay.

\subsection{Retrieval and the Gap to Oracle Accuracy}
\label{sec:results_routing}

\begin{figure*}[t]
    \centering
    \begin{subfigure}[b]{\textwidth}
        \centering
        \includegraphics[width=0.76\textwidth]{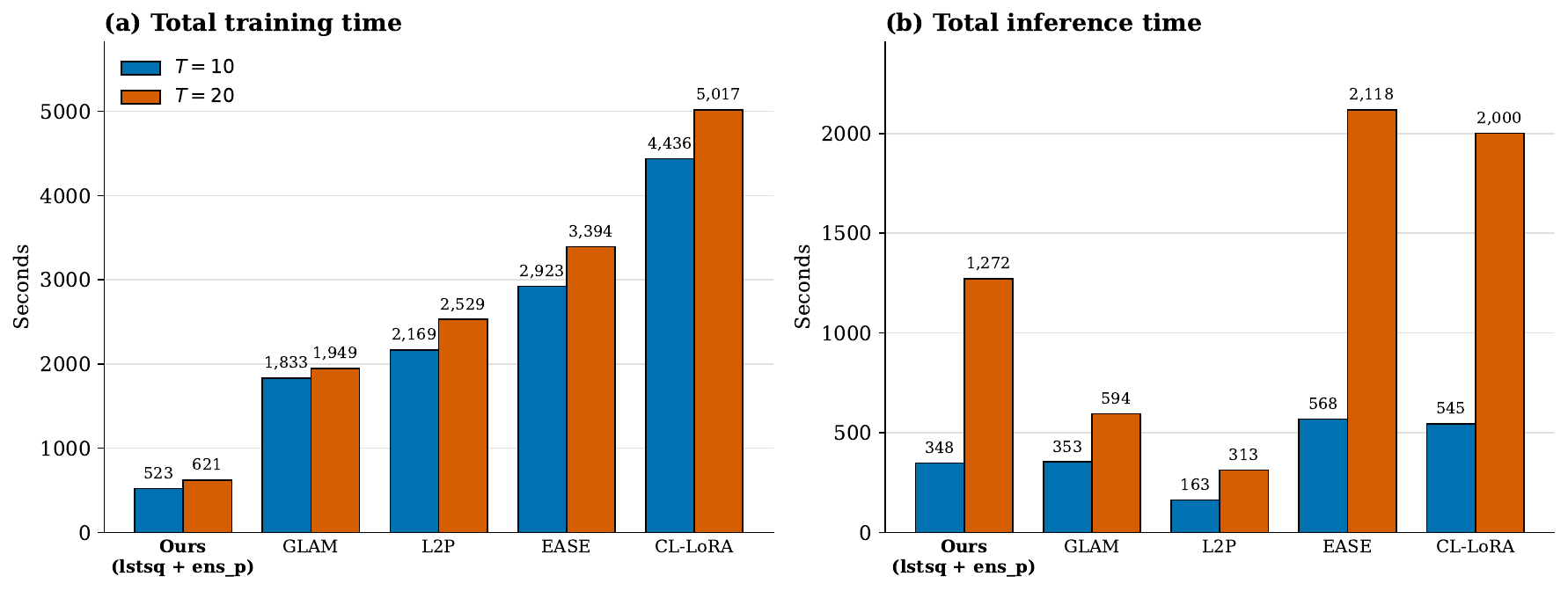}
        \caption{Total training and inference time.}
        \label{fig:method_efficiency}
    \end{subfigure}

    \vspace{0.25ex}

    \begin{subfigure}[b]{\textwidth}
        \centering
        \includegraphics[width=0.76\textwidth]{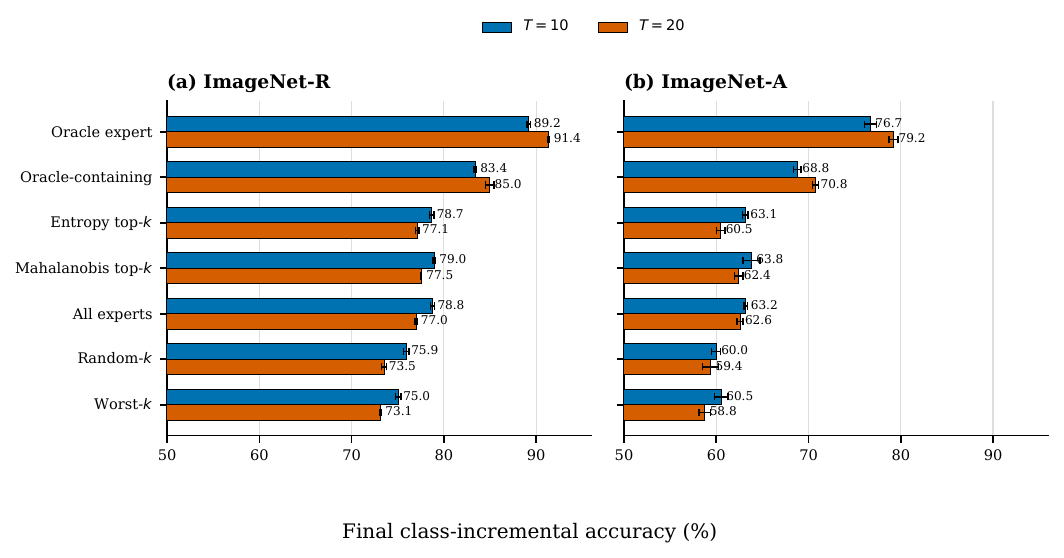}
        \caption{Routing stress test.}
        \label{fig:routing_stress}
    \end{subfigure}

    \caption{(a) Total training and inference time on ImageNet-R for 10 and 20 tasks. The controlled learner uses \texttt{lstsq+ens\_p}. (b) Candidate-set test with \texttt{lstsq}. The Mahalanobis top-\(k\) condition uses distance only for retrieval. All multi-expert conditions use entropy-weighted probabilities, with \(k=3\) for the restricted sets. Bars show mean final accuracy and error bars show standard deviations over three runs.}
    \label{fig:efficiency_and_routing}
\end{figure*}

How often does the router retrieve the correct task expert, and what happens when it does? On 20-task ImageNet-A, switching from entropy to Mahalanobis distance raises top-1 task identification from \(40.7\%\) to \(54.5\%\). The corresponding \texttt{lstsq} ensembles in panel B of Table~\ref{tab:master_results} differ by only \(1.84\) points in classification accuracy. These ensembles also use different combiners.

\paragraph{Holding the combiner fixed.}
Figure~\ref{fig:routing_stress} varies the candidate set under entropy-weighted probability ensembling. On ten-task ImageNet-R with \(k=3\), entropy retrieval reaches \(78.68\%\) and Mahalanobis retrieval reaches \(78.97\%\). Across the four ImageNet-R/A settings, combining the true expert with two random experts leaves accuracy \(5.80\)--\(8.45\) points below using that expert alone (Table~\ref{tab:routing_stress}).

\paragraph{Where the gap occurs.}
In a separate experiment on all eight settings, we use \texttt{lstsq+maha\_e} with \(k=5\). The correct expert appears in the selected set for \(94\%\) of images on average. Of the gap to the oracle, \(1.8\) points arise on images where the correct expert is missing and \(9.8\) on images where it is present. The latter contribution is larger in every setting (Appendix~\ref{app:routing_stress}). Thus even a router with high coverage can leave substantial room to improve how experts' predictions are combined.

\subsection{How Readout Choices Transfer Across Methods}
\label{sec:results_transfer}

\begin{table*}[t]
\centering
\caption{Change in final accuracy (percentage points) relative to each method's native readout in Table~\ref{tab:master_results}. Expert training is unchanged. Appendix~\ref{app:glam_readout} reports the additional GLAM comparison under two data-access protocols.}
\label{tab:transfer_deltas}
\small
\setlength{\tabcolsep}{4pt}
\resizebox{\textwidth}{!}{%
\begin{tabular}{l cc cc cc cc}
\toprule
& \multicolumn{2}{c}{CIFAR-100}
& \multicolumn{2}{c}{CUB-200}
& \multicolumn{2}{c}{ImageNet-R}
& \multicolumn{2}{c}{ImageNet-A} \\
\cmidrule(lr){2-3}\cmidrule(lr){4-5}
\cmidrule(lr){6-7}\cmidrule(lr){8-9}
Modified method
& \(T=10\) & \(T=20\) & \(T=10\) & \(T=20\)
& \(T=10\) & \(T=20\) & \(T=10\) & \(T=20\) \\
\midrule
EASE + \texttt{lstsq+ens\_p}
& \(+2.48\) & \(+3.88\) & \(+0.70\) & \(+0.50\)
& \(-1.48\) & \(-2.24\) & \(+2.62\) & \(+8.70\) \\

InfLoRA + \texttt{lstsq}
& \(+3.46\) & \(+4.54\) & \(+5.78\) & \(+14.47\)
& \(+1.87\) & \(+5.23\) & \(+9.73\) & \(+15.52\) \\

HiDe-LoRA + \texttt{lstsq+ens\_p}
& \(+2.97\) & \(+4.14\) & \(-0.28\) & \(-1.59\)
& \(-0.29\) & \(+0.16\) & \(+9.46\) & \(+10.81\) \\
\bottomrule
\end{tabular}%
}
\end{table*}

On 20-task ImageNet-A, changing only InfLoRA's readout raises its accuracy from \(41.83\%\) to \(57.35\%\). InfLoRA improves in all eight settings, but the gains are less consistent for the other methods. EASE loses accuracy on both ImageNet-R streams, and HiDe-LoRA on both CUB-200 streams. In total, accuracy improves in 19 of 24 settings. The mean gain across all 24 is \(4.21\) points (Table~\ref{tab:transfer_deltas}).

\paragraph{A common grid on EASE and LoRA.}
We evaluate all 18 combinations of three heads and six inference rules on EASE and LoRA, holding the backbone and data splits fixed. For both sets of experts, \texttt{lstsq} ranks ahead of \texttt{ridge-1k} and NCM when we average over rules, and Mahalanobis ensembling ranks first when we average over heads. The two rankings of all 18 configurations agree more closely in some settings than in others, with Spearman correlations ranging from \(0.35\) to \(0.86\). Configuration explains \(59\%\) of within-setting variation and the method--configuration interaction explains \(7\%\). On EASE, the average gap between \texttt{lstsq+maha\_e} and the best shared configuration in each setting is \(0.33\) points (Appendix~\ref{app:cross_method}).

\paragraph{Transfer to a changing representation.}
When we fit \texttt{lstsq} sequentially as GLAM learns each task, it improves on the native classifier only on CIFAR-100, by \(0.35\) and \(1.05\) points. Accuracy drops in the other six settings. Refitting the head on all training images with the final model requires replay, so we report that comparison separately in Appendix~\ref{app:glam_readout}.

\subsection{Efficiency}
\label{sec:results_efficiency}

As the ImageNet-R stream grows from 10 to 20 tasks, training time for \texttt{lstsq+ens\_p} rises from \(523\) to \(621\) seconds (Figure~\ref{fig:method_efficiency}). The increase is steeper at inference, from \(348\) to \(1{,}272\) seconds. A full scan evaluates every expert on each image even when we combine only \(k\) outputs. At \(T=20\), inference is faster than for EASE and CL-LoRA but slower than for GLAM and L2P.

To avoid a full scan, we use the frozen backbone once to select \(k\) experts by Mahalanobis distance, then evaluate only those experts. With entropy-weighted probabilities, mean accuracy rises from \(75.21\%\) at four passes per image to \(76.23\%\) at six. The full scan reaches \(77.92\%\) with Mahalanobis-weighted logits (Appendix~\ref{app:budget}). Since both routing and combination change, we cannot attribute this gap to the extra passes alone. Pass counts tell us how often we run the backbone, though individual passes can differ in FLOPs and runtime.

\section{Conclusion and Reporting Recommendations}
\label{sec:discussion}
\label{sec:conclusion}

With the same LoRA experts and Mahalanobis ensembling, \texttt{lstsq} outperforms \texttt{ridge-1k} but falls behind \texttt{ridge-10k}. A comparison with either ridge configuration alone would miss this reversal. Changing the readout can also narrow the gap between training methods. We therefore recommend comparing several readouts on the same experts and reporting the backbone, head, projection dimension, routing signal, and combiner alongside the training procedure.

In our experiments, most of the gap to the oracle comes from images for which the router already selects the correct expert. Reporting expert coverage alongside oracle accuracy helps reveal where the ensemble loses accuracy. The number of backbone passes gives readers a way to compare the cost of inference across rules.

\paragraph{Limitations.}
Our experiments use equal-sized, disjoint class increments, so each image has one reference expert. With overlapping classes or domains, several experts may be relevant. We use a single backbone for the main comparison, study merging only at \(T=10\), and compare the same readout grid across two training procedures. How the rankings change beyond these settings remains an open question.

\section*{Reproducibility Statement}
Section~\ref{sec:experimental_setup} and Appendix~\ref{app:implementation} describe the task streams, training protocol, readout parameters, and validation procedure. Appendices~\ref{app:factorial}, \ref{app:routing_stress}, and~\ref{app:comparisons} give the variance analyses, routing diagnostics, and matched comparisons. Appendix~\ref{app:budget} reports accuracy by inference budget.

\section*{Acknowledgments}
This research was partially supported by the FIS2 Grant from the Italian Ministry of University and Research (Grant ID: FIS2023-03382).

We acknowledge the CINECA award under the ISCRA initiative for the availability of high-performance computing resources and support.

\section*{Generative AI Declaration}
We used generative AI tools to assist with drafting and editing text, organizing the manuscript, preparing visualization code, formatting \LaTeX{}, and checking tables and statistical summaries against our reported results. We did not use generative AI to generate experimental observations. The authors take responsibility for the content of this paper.

\bibliography{iclr2027_conference}

@inproceedings{wu2022classincremental,
  title     = {Class-Incremental Learning With Strong Pre-Trained Models},
  author    = {Wu, Tz-Ying and Swaminathan, Gurumurthy and Li, Zhizhong
               and Ravichandran, Avinash and Vasconcelos, Nuno
               and Bhotika, Rahul and Soatto, Stefano},
  booktitle = {Proceedings of the IEEE/CVF Conference on Computer Vision
               and Pattern Recognition},
  pages     = {9601--9610},
  year      = {2022}
}

@inproceedings{feillet2025reality,
  title     = {A Reality Check on Pre-Training for Exemplar-Free
               Class-Incremental Learning},
  author    = {Feillet, Eva and Popescu, Adrian and Hudelot, C{\'e}line},
  booktitle = {Proceedings of the IEEE/CVF Winter Conference on
               Applications of Computer Vision},
  pages     = {7614--7625},
  year      = {2025}
}

@inproceedings{wang2022learning,
  title     = {Learning to Prompt for Continual Learning},
  author    = {Wang, Zifeng and Zhang, Zizhao and Lee, Chen-Yu and Zhang, Han
               and Sun, Ruoxi and Ren, Xiaoqi and Su, Guolong and Perot, Vincent
               and Dy, Jennifer and Pfister, Tomas},
  booktitle = {Proceedings of the IEEE/CVF Conference on Computer Vision
               and Pattern Recognition},
  year      = {2022}
}

@inproceedings{wang2022dualprompt,
  title     = {{DualPrompt}: Complementary Prompting for Rehearsal-Free
               Continual Learning},
  author    = {Wang, Zifeng and Zhang, Zizhao and Ebrahimi, Sayna and Sun, Ruoxi
               and Zhang, Han and Lee, Chen-Yu and Ren, Xiaoqi and Su, Guolong
               and Perot, Vincent and Dy, Jennifer and Pfister, Tomas},
  booktitle = {European Conference on Computer Vision},
  year      = {2022}
}

@inproceedings{smith2023coda,
  title     = {{CODA-Prompt}: Continual Decomposed Attention-Based Prompting
               for Rehearsal-Free Continual Learning},
  author    = {Smith, James Seale and Karlinsky, Leonid and Gutta, Vyshnavi
               and Cascante-Bonilla, Paola and Kim, Donghyun and Arbelle, Assaf
               and Panda, Rameswar and Feris, Rogerio and Kira, Zsolt},
  booktitle = {Proceedings of the IEEE/CVF Conference on Computer Vision
               and Pattern Recognition},
  year      = {2023}
}

@inproceedings{wang2023hideprompt,
  title     = {Hierarchical Decomposition of Prompt-Based Continual Learning:
               Rethinking Obscured Sub-Optimality},
  author    = {Wang, Liyuan and Xie, Jingyi and Zhang, Xingxing
               and Huang, Mingyi and Su, Hang and Zhu, Jun},
  booktitle = {Advances in Neural Information Processing Systems},
  year      = {2023}
}

@inproceedings{gao2024consistent,
  title     = {Consistent Prompting for Rehearsal-Free Continual Learning},
  author    = {Gao, Zhanxin and Cen, Jun and Chang, Xiaobin},
  booktitle = {Proceedings of the IEEE/CVF Conference on Computer Vision
               and Pattern Recognition},
  pages     = {28463--28473},
  year      = {2024}
}

@inproceedings{zhou2024ease,
  title     = {Expandable Subspace Ensemble for Pre-Trained Model-Based
               Class-Incremental Learning},
  author    = {Zhou, Da-Wei and Sun, Hai-Long and Ye, Han-Jia
               and Zhan, De-Chuan},
  booktitle = {Proceedings of the IEEE/CVF Conference on Computer Vision
               and Pattern Recognition},
  pages     = {23554--23564},
  year      = {2024}
}

@inproceedings{liang2024inflora,
  title     = {{InfLoRA}: Interference-Free Low-Rank Adaptation for
               Continual Learning},
  author    = {Liang, Yan-Shuo and Li, Wu-Jun},
  booktitle = {Proceedings of the IEEE/CVF Conference on Computer Vision
               and Pattern Recognition},
  year      = {2024}
}

@inproceedings{wu2025sdlora,
  title     = {{SD-LoRA}: Scalable Decoupled Low-Rank Adaptation for
               Class-Incremental Learning},
  author    = {Wu, Yichen and Piao, Hongming and Huang, Long-Kai
               and Wang, Renzhen and Li, Wanhua and Pfister, Hanspeter
               and Meng, Deyu and Ma, Kede and Wei, Ying},
  booktitle = {International Conference on Learning Representations},
  year      = {2025}
}

@inproceedings{he2025cllora,
  title     = {{CL-LoRA}: Continual Low-Rank Adaptation for Rehearsal-Free
               Class-Incremental Learning},
  author    = {He, Jiangpeng and Duan, Zhihao and Zhu, Fengqing},
  booktitle = {Proceedings of the IEEE/CVF Conference on Computer Vision
               and Pattern Recognition},
  year      = {2025}
}

@article{testa2025glam,
  title   = {{GLAM}: Efficient Continual Learning at Scale via Grouped
             {LoRA} Adapter Merging},
  author  = {Testa, Irene and Quarantiello, Luigi and Coleman, Eric Nuertey
             and Mukherjee, Samrat and Hurtado, Julio and Lomonaco, Vincenzo},
  journal = {arXiv preprint arXiv:2509.13211},
  year    = {2025}
}

@inproceedings{wortsman2022modelsoups,
  title     = {Model Soups: Averaging Weights of Multiple Fine-Tuned Models
               Improves Accuracy Without Increasing Inference Time},
  author    = {Wortsman, Mitchell and Ilharco, Gabriel and Gadre, Samir Ya
               and Roelofs, Rebecca and Gontijo-Lopes, Raphael
               and Morcos, Ari and Namkoong, Hongseok and Farhadi, Ali
               and Carmon, Yair and Kornblith, Simon and Schmidt, Ludwig},
  booktitle = {International Conference on Machine Learning},
  year      = {2022}
}

@inproceedings{ilharco2023taskarithmetic,
  title     = {Editing Models with Task Arithmetic},
  author    = {Ilharco, Gabriel and Ribeiro, Marco Tulio and Wortsman, Mitchell
               and Gururangan, Suchin and Schmidt, Ludwig
               and Hajishirzi, Hannaneh and Farhadi, Ali},
  booktitle = {International Conference on Learning Representations},
  year      = {2023}
}

@inproceedings{yadav2023ties,
  title     = {{TIES-Merging}: Resolving Interference When Merging Models},
  author    = {Yadav, Prateek and Tam, Derek and Choshen, Leshem
               and Raffel, Colin and Bansal, Mohit},
  booktitle = {Advances in Neural Information Processing Systems},
  year      = {2023}
}

@inproceedings{yu2024dare,
  title     = {Language Models Are Super Mario: Absorbing Abilities from
               Homologous Models as a Free Lunch},
  author    = {Yu, Le and Yu, Bowen and Yu, Haiyang and Huang, Fei
               and Li, Yongbin},
  booktitle = {International Conference on Machine Learning},
  year      = {2024}
}

@inproceedings{davari2024breadcrumbs,
  title     = {Model Breadcrumbs: Scaling Multi-Task Model Merging with
               Sparse Masks},
  author    = {Davari, MohammadReza and Belilovsky, Eugene},
  booktitle = {European Conference on Computer Vision},
  pages     = {270--287},
  year      = {2024}
}

@article{zhou2024revisiting,
  title   = {Revisiting Class-Incremental Learning with Pre-Trained Models:
             Generalizability and Adaptivity Are All You Need},
  author  = {Zhou, Da-Wei and Cai, Zi-Wen and Ye, Han-Jia
             and Zhan, De-Chuan and Liu, Ziwei},
  journal = {International Journal of Computer Vision},
  year    = {2024}
}

@inproceedings{mcdonnell2023ranpac,
  title     = {{RanPAC}: Random Projections and Pre-Trained Models for
               Continual Learning},
  author    = {McDonnell, Mark D. and Gong, Dong and Parvaneh, Amin
               and Abbasnejad, Ehsan and van den Hengel, Anton},
  booktitle = {Advances in Neural Information Processing Systems},
  volume    = {36},
  year      = {2023}
}

@inproceedings{goswami2023fecam,
  title     = {{FeCAM}: Exploiting the Heterogeneity of Class Distributions
               in Exemplar-Free Continual Learning},
  author    = {Goswami, Dipam and Liu, Yuyang and Twardowski, Bart{\l}omiej
               and van de Weijer, Joost},
  booktitle = {Advances in Neural Information Processing Systems},
  volume    = {36},
  year      = {2023}
}

@inproceedings{zhang2023slca,
  title     = {{SLCA}: Slow Learner with Classifier Alignment for Continual
               Learning on a Pre-Trained Model},
  author    = {Zhang, Gengwei and Wang, Liyuan and Kang, Guoliang
               and Chen, Ling and Wei, Yunchao},
  booktitle = {Proceedings of the IEEE/CVF International Conference on
               Computer Vision},
  pages     = {19148--19158},
  year      = {2023}
}

@article{COLEMAN2026134502,
title = {Parameter-Efficient continual fine-tuning: A survey},
journal = {Neurocomputing},
volume = {701},
pages = {134502},
year = {2026},
issn = {0925-2312},
doi = {https://doi.org/10.1016/j.neucom.2026.134502},
url = {https://www.sciencedirect.com/science/article/pii/S0925231226019004},
author = {Eric Nuertey Coleman and Luigi Quarantiello and Ziyue Liu and Qinwen Yang and Samrat Mukherjee and Julio Hurtado and Vincenzo Lomonaco}
}
\bibliographystyle{iclr2027_conference}
\clearpage
\appendix
\raggedbottom
\section{Implementation Details and Hyperparameters}
\label{app:implementation}

\subsection{Compute Environment}

\begin{center}
\begin{tabular}{ll}
\toprule
Component & Configuration \\
\midrule
Cluster & Leonardo (CINECA), SLURM \code{boost_usr_prod} partition \\
GPU & One NVIDIA A100 per job \\
CPU and memory & 8 CPU cores and 40 GB RAM per job \\
Python & 3.11.7 \\
PyTorch & 2.5.1 with CUDA 12.1 \\
\code{timm} & 1.0.27 \\
NumPy & 2.4.4 \\
Precision & bfloat16 for feature extraction, float32 for head fitting \\
\bottomrule
\end{tabular}
\end{center}

All experiments use a single GPU. Pretrained weights are cached locally, and
the Hugging Face Hub is accessed in offline mode during execution.

\subsection{Backbones}

The main experiments use an ImageNet-21K pretrained ViT-B/16 at
$224\times224$ resolution. The matched-resolution backbone diagnostic uses
the following models.

\begin{center}
\begin{tabular}{llll}
\toprule
Backbone & Implementation identifier & Patch & Patch tokens \\
\midrule
ViT-B/16 & \code{vit_base_patch16_224} & 16 & 196 \\
CLIP ViT-B/16 & \code{vit_base_patch16_clip_224.openai} & 16 & 196 \\
DINOv2 ViT-B/14 & \code{vit_base_patch14_dinov2.lvd142m} & 14 & 256 \\
\bottomrule
\end{tabular}
\end{center}

DINOv2 is evaluated at 224 pixels using positional-embedding interpolation.
It retains its patch size of 14 and therefore processes 256 tokens. This
comparison controls input resolution, but not architecture or pretraining.
The backbone remains frozen throughout training.

\subsection{Task-Specific LoRA Experts}

\begin{center}
\begin{tabular}{ll}
\toprule
Hyperparameter & Value \\
\midrule
Rank $r$ & 8 \\
Scaling parameter $\alpha$ & 32 \\
Injection sites & Attention and MLP projection layers \\
SVD retained energy & 0.90 \\
Maximum stored rank after compression & 8 \\
\bottomrule
\end{tabular}
\end{center}

Each task starts from the same frozen backbone and learns an independent LoRA
update. Experts are not stacked. After training, the dense update is compressed
by truncated SVD for storage and then frozen.

\subsection{Expert Training}

\begin{center}
\begin{tabular}{ll}
\toprule
Hyperparameter & Value \\
\midrule
Optimizer & AdamW with zero weight decay \\
Learning rate & $5\times10^{-4}$ \\
Batch size & 128 \\
Epochs & 5 for CIFAR-100, 15 for the other benchmarks \\
Objective & Cross-entropy with a temporary task-local classifier \\
\bottomrule
\end{tabular}
\end{center}

The temporary classifier is discarded after each expert is trained.

\subsection{Classification Heads}

\begin{center}
\begin{tabular}{p{0.14\textwidth}p{0.56\textwidth}p{0.20\textwidth}}
\toprule
Head & Definition & Default setting \\
\midrule
\code{ncm} & Cosine similarity to running class centroids & Sufficient statistics \\
\code{gauss} & Class-conditional diagonal Gaussian & Shrinkage $0.5$ \\
\code{ridge} & Ridge regression on fixed random-ReLU features & 1,000 features, $\lambda=100$ \\
\code{lstsq} & Regularized least squares in the original feature space & $\lambda=100$ \\
\code{linear} & SGD-trained linear classifier using stored features & Feature-replay comparator \\
\code{linmask} & SGD-trained linear classifier using only current-task features and outputs & No feature buffer \\
\bottomrule
\end{tabular}
\end{center}

Only \code{linear} stores earlier features for replay. The Gaussian head is used in the merging study. The main grid excludes it.

\subsection{Routing and Expert Combination}

The original grid and the matched head comparison both use \(k=5\) and \(\tau=1\) for top-\(k\) rules. Lower temperatures concentrate weight on higher-ranked experts.

\begin{center}
\begin{tabular}{p{0.18\textwidth}p{0.70\textwidth}}
\toprule
Rule & Description \\
\midrule
\code{select} & Select the expert with minimum predictive entropy. \\
\code{ens} & Combine top-$k$ logits using entropy-derived weights. \\
\code{ens_p} & Combine top-$k$ probabilities using entropy-derived weights. \\
\code{vote} & Take the majority prediction over all experts. \\
\code{merge} & Combine selected LoRA updates in parameter space. \\
\code{maha_s} & Select one expert using Mahalanobis distance. \\
\code{maha_e} & Standardize distances across experts for each image, select the \(k\) smallest, then combine logits using Equation~\ref{eq:routing_and_weights}. \\
\bottomrule
\end{tabular}
\end{center}

In Figure~\ref{fig:routing_stress}, Mahalanobis distance selects candidates. Entropy weights their probabilities. Table~\ref{tab:transfer_deltas} also uses probability ensembling for methods with multiple experts.

\subsection{Evaluation Protocol}
\label{app:eval_protocol}

Readouts share the same experts and class orders within each run (seeds 0, 1, and 2). RanPAC uses a different class-order sampler (Appendix~\ref{app:comparisons}). Timings use common hardware and evaluation scope, with each method's own training schedule.

\paragraph{Held-out validation.}
We reserve \(10\%\) of each class's training images before training. Across eight settings and three seeds, validation favors \code{lstsq+maha_e} among the original heads and rules, with \(k=5\), \(\tau=1\), and shrinkage \(0.5\). Increasing \(\lambda\) from \(100\) to \(1{,}000\) raises validation accuracy from \(76.76\%\) to \(76.79\%\). In the expanded grid, validation selects \code{ridge-10k+maha_e} with \(\lambda=10^4\) at \(78.10\%\).

\paragraph{Matched tests.}
Table~\ref{tab:capacity} uses \(k=5\) and \(\tau=1\). Its \code{lstsq+maha_e} reference retains \(\lambda=100\) and shrinkage \(0.5\), averaging \(77.92\%\) on test. Tuning \(k\) and \(\tau\), the least-squares penalty, shrinkage, or the head--rule pair separately by dataset yields \(77.90\%\), \(77.92\%\), \(77.95\%\), and \(77.80\%\), respectively.

\clearpage
\subsection{Temperature and Number of Selected Experts}

Table~\ref{tab:tau_k} varies $\tau$ and $k$ for \code{lstsq} with
\code{maha_e} on CIFAR-100 with $T=10$, seed 0, and the ImageNet-21K
pretrained ViT-B/16.

\begin{table}[H]
\centering
\caption{Final class-incremental accuracy (\%) for different values of $k$ and
$\tau$.}
\label{tab:tau_k}
\begin{tabular}{lcccccc}
\toprule
$k$ / $\tau$ & 0.25 & 0.5 & 1 & 2 & 5 & 10 \\
\midrule
1  & 89.32 & 89.32 & 89.32 & 89.32 & 89.32 & 89.32 \\
2  & 90.50 & 90.58 & 90.78 & 90.77 & 90.69 & 90.58 \\
3  & 90.60 & 90.87 & 90.97 & 90.86 & 90.82 & 90.78 \\
5  & 90.61 & 90.90 & \textbf{91.00} & 90.86 & 90.66 & 90.61 \\
7  & 90.61 & 90.91 & 90.91 & 90.74 & 90.50 & 90.36 \\
10 & 90.61 & 90.91 & 90.92 & 90.67 & 90.33 & 90.11 \\
\bottomrule
\end{tabular}
\end{table}

The highest accuracy in this single-seed diagnostic is \(91.00\%\), at \(k=5\) and \(\tau=1\). The validation study across all eight settings also selects this pair (Appendix~\ref{app:eval_protocol}).

\section{Backbone Comparison at 224 Pixels for Seed 0}
\label{app:backbone_224}

This diagnostic fixes the \code{lstsq} head and \code{maha_e} inference rule
and evaluates all backbones at $224\times224$ resolution, matching the
configuration in Figure~\ref{fig:backbone_comparison}. The figure reports the
three-run means, while Table~\ref{tab:backbone_224} provides the seed-0 values
for reproducibility.

\begin{table}[H]
\centering
\caption{Final class-incremental accuracy (\%) in the matched-resolution
backbone diagnostic.}
\label{tab:backbone_224}
\begin{tabular}{llccc}
\toprule
Dataset & Tasks & ViT-B/16 & CLIP ViT-B/16 & DINOv2 ViT-B/14 \\
\midrule
CIFAR-100 & 10 & \textbf{91.28} & 78.69 & 90.26 \\
CIFAR-100 & 20 & \textbf{90.23} & 76.32 & 89.29 \\
CUB-200 & 10 & \textbf{85.54} & 70.75 & 85.45 \\
CUB-200 & 20 & \textbf{83.72} & 65.95 & 83.26 \\
ImageNet-R & 10 & 78.63 & 78.72 & \textbf{84.56} \\
ImageNet-R & 20 & 76.13 & 76.47 & \textbf{83.85} \\
ImageNet-A & 10 & 61.98 & 57.35 & \textbf{73.76} \\
ImageNet-A & 20 & 57.10 & 51.52 & \textbf{69.96} \\
\bottomrule
\end{tabular}
\end{table}

At this resolution, ViT-B/16 has the highest seed-0 accuracy on CIFAR-100 and CUB-200, while DINOv2 leads on ImageNet-R and ImageNet-A.

\section{Head and Inference-Rule Factorial Analysis}
\label{app:factorial}

In this analysis, \code{ridge} denotes \code{ridge-1k}.
The balanced factorial grid contains five heads, seven inference rules, four
datasets, two stream lengths, and three seeds, for 840 observations. We fit
the fixed-effects model
\[
\mathrm{Acc} \sim \mathrm{Head} + \mathrm{Rule}
+ \mathrm{Head}{:}\mathrm{Rule} + \mathrm{Dataset} + T,
\]
treating seeds as replicates and reporting
$\eta^2=\mathrm{SS}_{\mathrm{term}}/\mathrm{SS}_{\mathrm{total}}$. Each rule specifies how to select or combine experts, including the routing signal where applicable. This design does not identify a separate main effect of the routing signal.

\begin{table}[H]
\centering
\caption{Variance shares (\%). The first column of values uses total variation in the original five-head grid. The last two use the variation remaining after removing dataset and stream length in each grid. Both grids have seven rules. Rounded shares may not sum to \(100\%\).}
\label{tab:design_variance}
\small
\begin{tabular}{@{}lccc@{}}
\toprule
& Total & \multicolumn{2}{c}{After removing dataset and \(T\)} \\
\cmidrule(lr){3-4}
Term & Full grid & Full grid & Without \code{linmask} \\
\midrule
Dataset & 51.1 & -- & -- \\
\(T\) & 2.8 & -- & -- \\
Classification head & 31.7 & 68.8 & 34.3 \\
Inference rule & 3.1 & 6.7 & 23.9 \\
Head \(\times\) rule & 2.7 & 5.9 & 21.8 \\
Residual & 8.5 & 18.4 & 20.0 \\
\bottomrule
\end{tabular}
\end{table}

The last two columns express each term's sum of squares as a fraction of the variation left after accounting for dataset and stream length. In the full grid, \(46.1\%\) remains after subtracting the shares for dataset (\(51.1\%\)) and stream length (\(2.8\%\)). The head accounts for \(31.7\%\) of total variation. Dividing \(31.7\) by \(46.1\) gives its share of the remainder, approximately \(68.8\%\). The last column uses a separate fit excluding \code{linmask}.

Together, the head, rule, and interaction account for \(81.4\%\) of the remaining variation in the full grid and \(80.0\%\) without \code{linmask}. Removing this head makes the interaction almost as large as the rule effect.

\paragraph{Changing the random-feature head.}
The validation runs with \code{ridge-10k} cover three common rules, namely entropy selection, probability ensembling, and Mahalanobis ensembling. In this four-head subset, replacing \code{ridge-1k} with \code{ridge-10k} changes the shares for the head, rule, and interaction from \(34.5\%\), \(25.2\%\), and \(18.8\%\) to \(45.5\%\), \(19.4\%\), and \(18.6\%\), respectively. The combined share rises from \(78.5\%\) to \(83.5\%\). These two estimates use the same three rules and should be compared only with each other.

\subsection{Average Effects and Interactions}

Table~\ref{tab:factorial_effects} reports marginal means relative to the grand
mean of 68.5\%. Each effect averages over the other factors in the original grid.

\begin{table}[H]
\centering
\caption{Centered main effects in accuracy points.}
\label{tab:factorial_effects}
\begin{tabular}{lc@{\hspace{2.5em}}lc}
\toprule
Head & Effect & Inference rule & Effect \\
\midrule
\code{lstsq}   & $+7.1$  & \code{maha_e} & $+4.1$ \\
\code{ridge}   & $+5.4$  & \code{maha_s} & $+4.0$ \\
\code{linear}  & $+5.3$  & \code{ens}    & $-0.7$ \\
\code{ncm}     & $-0.8$  & \code{merge}  & $-0.9$ \\
\code{linmask} & $-17.0$ & \code{ens_p}  & $-0.9$ \\
                 &         & \code{vote}   & $-1.5$ \\
                 &         & \code{select} & $-4.1$ \\
\bottomrule
\end{tabular}
\end{table}

The largest negative deviations from an additive model occur for \code{ncm+select} (\(-8.2\) points) and \code{lstsq+maha_s} (\(-4.3\)). Positive deviations include \code{linmask+maha_s} (\(+5.8\)), \code{linear+select} (\(+4.4\)), and NCM with either Mahalanobis rule (\(+3.6\) each).

\clearpage
\subsection{Rank Stability Across Datasets}

The mean pairwise Spearman correlation is 0.85 for head rankings and 0.94 for
inference-rule rankings. The table below lists each ranking in descending order.

\begin{center}
\begin{tabular}{p{0.16\textwidth}p{0.74\textwidth}}
\toprule
Dataset & Ranking \\
\midrule
CIFAR-100 heads & \code{lstsq} $>$ \code{ridge} $>$ \code{linear} $>$ \code{ncm} $>$ \code{linmask} \\
CUB-200 heads & \code{lstsq} $>$ \code{ridge} $>$ \code{linear} $>$ \code{ncm} $>$ \code{linmask} \\
ImageNet-R heads & \code{linear} $>$ \code{lstsq} $>$ \code{ridge} $>$ \code{ncm} $>$ \code{linmask} \\
ImageNet-A heads & \code{lstsq} $>$ \code{linear} $>$ \code{ridge} $>$ \code{ncm} $>$ \code{linmask} \\
\midrule
CIFAR-100 rules & \code{maha_s} $>$ \code{maha_e} $>$ \code{ens} $>$ \code{merge} $>$ \code{ens_p} $>$ \code{vote} $>$ \code{select} \\
CUB-200 rules & \code{maha_e} $>$ \code{maha_s} $>$ \code{ens} $>$ \code{ens_p} $>$ \code{merge} $>$ \code{vote} $>$ \code{select} \\
ImageNet-R rules & \code{maha_e} $>$ \code{maha_s} $>$ \code{ens} $>$ \code{merge} $>$ \code{ens_p} $>$ \code{vote} $>$ \code{select} \\
ImageNet-A rules & \code{maha_e} $>$ \code{maha_s} $>$ \code{merge} $>$ \code{ens} $>$ \code{ens_p} $>$ \code{vote} $>$ \code{select} \\
\bottomrule
\end{tabular}
\end{center}

\begin{figure}[H]
\centering
\includegraphics[width=0.85\textwidth]{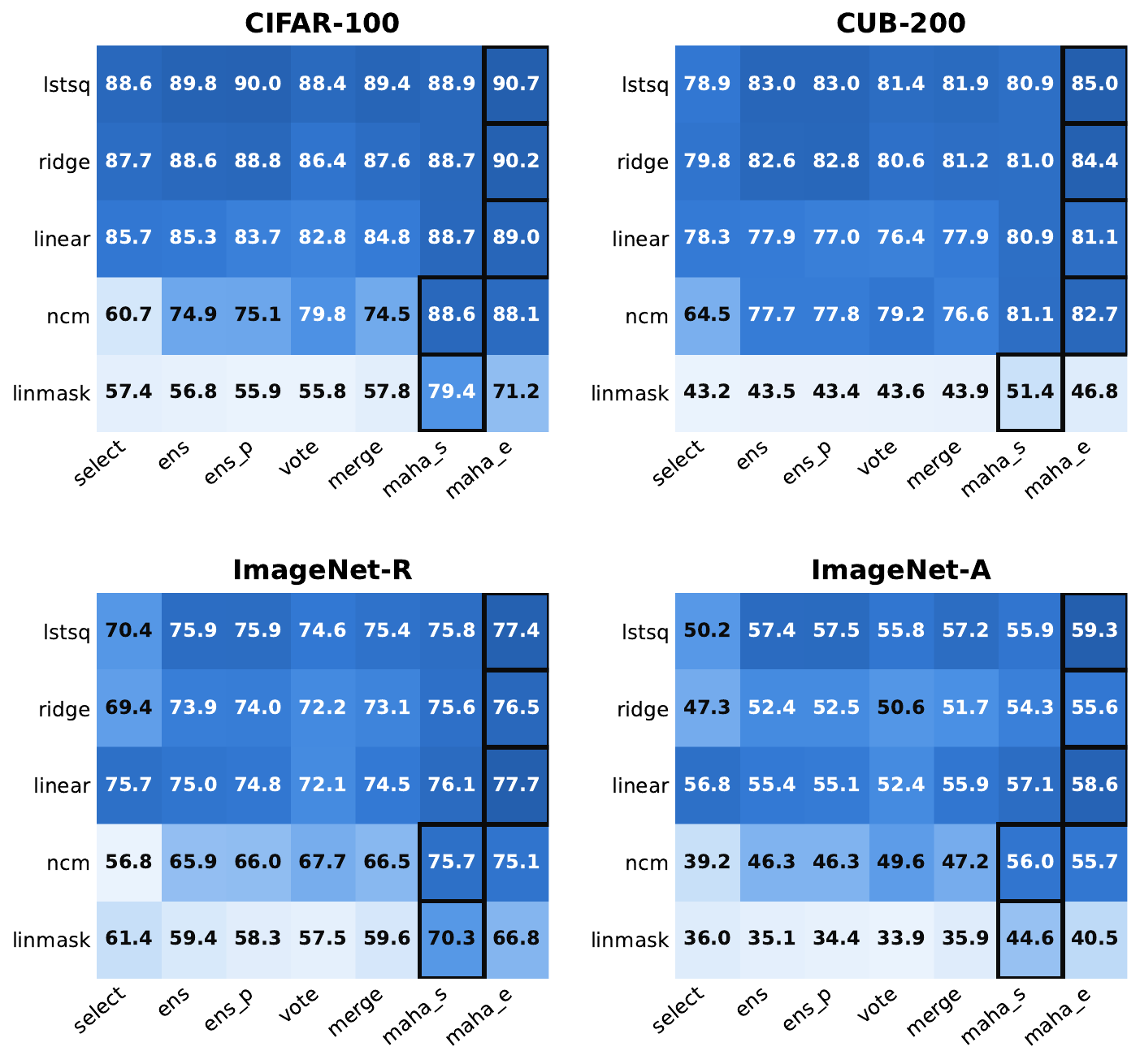}
\caption{Final class-incremental accuracy for each head and inference rule
using the ImageNet-21K pretrained ViT-B/16. Values are averaged over both
stream lengths and three runs. Each outlined cell marks the strongest rule for
that head.}
\label{fig:app_head_rule}
\end{figure}

\clearpage
\section{Classification Heads and Parameter Merging}
\label{app:parameter_merging}

After task $t$, the LoRA updates learned so far are combined with uniform coefficients using each parameter-merging rule, and the merged model is evaluated with a closed-form head. This $T=10$ analysis uses no per-sample routing or learned merging coefficients. The merged model changes with every new expert, so features extracted for earlier classes no longer match it. We therefore compare two protocols for fitting the head, each with at most 200 training images per class:
\begin{itemize}
    \item \textbf{Without previous-task images.} After each task, the head is updated once with the images of the new task, using the merge of the experts learned so far. Earlier images are never revisited, and the resulting feature drift is not corrected. This protocol follows the data-access rule of our other experiments.
    \item \textbf{With previous-task images.} After the last task, the head is refitted on images of all tasks, using the merge of all ten experts. This is a form of replay, limited to the head. We report it only as a reference for the accuracy that is reachable without feature drift.
\end{itemize}

\begin{table}[h]
\centering
\caption{Mean final class-incremental accuracy (\%) across the four $T=10$ benchmarks for each head and parameter-merging rule, averaged over three runs. The best merging rule for each head is shown in bold.}
\label{tab:merging}
\resizebox{\linewidth}{!}{%
\begin{tabular}{lcccccccc}
\toprule
Head & Linear & TIES & DARE & SLERP & TA & DARE-TIES & Breadcrumbs & Concat. \\
\midrule
\multicolumn{9}{l}{\textit{Without previous-task images}} \\
\texttt{ncm}   & \textbf{76.05} & 69.98 & 76.00 & 68.56 & 60.91 & 61.65 & 73.28 & 20.25 \\
\texttt{lstsq} & \textbf{78.38} & 74.04 & 78.35 & 72.73 & 68.97 & 68.05 & 76.30 & 27.98 \\
\texttt{ridge} & \textbf{76.65} & 72.36 & 76.58 & 70.17 & 66.24 & 65.78 & 74.73 & 25.77 \\
\texttt{gauss} & \textbf{76.53} & 71.48 & 76.47 & 67.98 & 63.10 & 63.18 & 74.91 & 20.17 \\
\midrule
\multicolumn{9}{l}{\textit{With previous-task images (head refitted after the last task)}} \\
\texttt{ncm}   & \textbf{77.42} & 75.49 & 77.41 & 76.51 & 72.33 & 71.51 & 77.08 & 39.06 \\
\texttt{lstsq} & \textbf{79.44} & 78.02 & 79.34 & 78.74 & 75.75 & 75.06 & 79.19 & 51.91 \\
\texttt{ridge} & 77.64 & 77.03 & 77.56 & 77.20 & 74.47 & 73.90 & \textbf{78.10} & 49.54 \\
\texttt{gauss} & \textbf{78.44} & 76.63 & 78.39 & 77.96 & 73.71 & 72.87 & 78.04 & 40.88 \\
\bottomrule
\end{tabular}}
\end{table}

\paragraph{Without previous-task images.} Direct linear merging is strongest for all four heads, and DARE stays within 0.1 points of it (Table~\ref{tab:merging}). With the fixed \texttt{lstsq} head, linear merging reaches 90.49, 86.73, 76.95, and 59.34 on CIFAR-100, CUB-200, ImageNet-R, and ImageNet-A, respectively. It trails RanPAC by 1.0 point on CIFAR-100 and 2.3 points on CUB-200, and exceeds it by 1.1 points on ImageNet-R and 4.4 points on ImageNet-A. The choice of merging rule matters: with \texttt{lstsq}, Breadcrumbs loses 2.1 points on average relative to linear merging, TIES 4.3, SLERP 5.7, task arithmetic 9.4, and DARE-TIES 10.3, while concatenation fails sharply. SLERP is defined for two inputs, so it merges only two of the learned experts.

\paragraph{With previous-task images.} Refitting the head on images of all tasks raises the accuracy of every head and merging rule, but by very different amounts. With \texttt{lstsq}, linear merging and DARE gain only about 1 point, whereas SLERP, task arithmetic, and DARE-TIES gain 6 to 7 points and concatenation gains 23.9. More than half of each rule's deficit to linear merging without previous-task images therefore disappears once the head matches the final merged model, except for concatenation, which remains far behind. Simple averaging is thus not only among the most accurate rules but also among those that depend least on access to old data.

The generic \texttt{merge} rule has a centered effect of $-0.9$ in the full factorial grid (Table~10) because that quantity averages over every head, dataset, and stream length. It does not contradict the strong conditional configurations in this dedicated merging study.

\clearpage
\section{GLAM With and Without Access to Earlier Images}
\label{app:glam_readout}

Both protocols replace GLAM's classifier alignment with \code{lstsq}. Sequential fitting uses statistics collected at task arrival. Replay fits the head on all training images through the final model. Both test on the final model.

\begin{table}[H]
\centering
\caption{GLAM accuracy (\%, means with standard deviations where available). \(\Delta\) is the sequential mean minus the native mean in points.}
\label{tab:glam_replacement}
\small
\begin{tabular}{@{}lrcccc@{}}
\toprule
Dataset & \(T\) & Native & Sequential & \(\Delta\) & Replay \\
\midrule
CIFAR-100 & 10 & 86.77$\pm$0.22 & 87.12 & $+0.35$ & 90.16$\pm$0.49 \\
CIFAR-100 & 20 & 87.43$\pm$0.50 & 88.48 & $+1.05$ & 91.02$\pm$0.07 \\
CUB-200 & 10 & 77.18$\pm$0.82 & 75.04 & $-2.14$ & 81.26$\pm$0.56 \\
CUB-200 & 20 & 75.67$\pm$1.39 & 73.63 & $-2.04$ & 80.90$\pm$0.59 \\
ImageNet-R & 10 & 75.02$\pm$0.62 & 72.95 & $-2.07$ & 74.96$\pm$0.27 \\
ImageNet-R & 20 & 73.78$\pm$0.18 & 72.47 & $-1.31$ & 74.32$\pm$0.09 \\
ImageNet-A & 10 & 56.81$\pm$0.09 & 52.49 & $-4.32$ & 55.94$\pm$0.57 \\
ImageNet-A & 20 & 57.99$\pm$0.02 & 53.28 & $-4.71$ & 57.10$\pm$0.39 \\
\bottomrule
\end{tabular}
\end{table}

Table~\ref{tab:glam_replacement} shows that on 20-task CUB-200, sequential fitting reduces accuracy by \(2.04\) points. Replay raises it by \(5.23\) points. Access to earlier images reverses the direction of the comparison.

\section{Entropy- and Mahalanobis-Based Ensembling}
\label{app:ensemble_comparison}

The differences subtract the accuracy of \code{ens_p} from that of \code{maha_e} at a fixed head on ViT-B/16.

\begin{table}[H]
\centering
\caption{Comparison at $T=10$. Values are final accuracy (\%, mean $\pm$
standard deviation over three runs).}
\label{tab:ensemble_t10}
\begin{tabular}{lcccc}
\toprule
Configuration & CIFAR-100 & CUB-200 & ImageNet-R & ImageNet-A \\
\midrule
\code{lstsq + ens_p} & 90.74$\pm$0.14 & 84.43$\pm$0.16 & 77.32$\pm$0.18 & 59.40$\pm$0.28 \\
\code{lstsq + maha_e} & 91.39$\pm$0.09 & 86.04$\pm$0.35 & 78.66$\pm$0.08 & 61.26$\pm$0.55 \\
\code{ridge + ens_p} & 89.81$\pm$0.12 & 84.35$\pm$0.23 & 75.52$\pm$0.16 & 54.03$\pm$0.47 \\
\code{ridge + maha_e} & 90.90$\pm$0.13 & 85.64$\pm$0.32 & 77.82$\pm$0.48 & 57.29$\pm$0.49 \\
\midrule
$\Delta$ \code{lstsq} & $+0.65$ & $+1.61$ & $+1.34$ & $+1.86$ \\
$\Delta$ \code{ridge} & $+1.09$ & $+1.29$ & $+2.30$ & $+3.25$ \\
\bottomrule
\end{tabular}
\end{table}

\begin{table}[H]
\centering
\caption{Comparison at $T=20$. Values are final accuracy (\%, mean $\pm$
standard deviation over three runs).}
\label{tab:ensemble_t20}
\begin{tabular}{lcccc}
\toprule
Configuration & CIFAR-100 & CUB-200 & ImageNet-R & ImageNet-A \\
\midrule
\code{lstsq + ens_p} & 89.28$\pm$0.27 & 81.67$\pm$0.26 & 74.55$\pm$0.15 & 55.60$\pm$0.52 \\
\code{lstsq + maha_e} & 90.07$\pm$0.45 & 83.89$\pm$0.23 & 76.22$\pm$0.26 & 57.44$\pm$0.24 \\
\code{ridge + ens_p} & 87.82$\pm$0.11 & 81.23$\pm$0.06 & 72.53$\pm$0.37 & 50.97$\pm$0.73 \\
\code{ridge + maha_e} & 89.43$\pm$0.37 & 83.15$\pm$0.16 & 75.21$\pm$0.24 & 53.89$\pm$0.43 \\
\midrule
$\Delta$ \code{lstsq} & $+0.79$ & $+2.21$ & $+1.67$ & $+1.84$ \\
$\Delta$ \code{ridge} & $+1.61$ & $+1.92$ & $+2.68$ & $+2.92$ \\
\bottomrule
\end{tabular}
\end{table}

Across Tables~\ref{tab:ensemble_t10} and~\ref{tab:ensemble_t20}, \code{lstsq+maha_e} outperforms \code{lstsq+ens_p} in all 24 pairs by \(1.50\) points on average (\(95\%\) CI \([1.25,1.75]\)). It also outperforms \code{ridge-1k+maha_e} in all 24 pairs by \(1.45\) points on average (\(95\%\) CI \([0.92,2.05]\)).

\clearpage
\section{Expert Retrieval and Combination}
\label{app:routing_stress}

\paragraph{Varying the candidate set.}
We use the \code{lstsq} head and entropy-weighted probability ensembling. Restricted sets have \(k=3\) experts. The oracle-containing set includes the true task expert and two uniformly sampled alternatives. In the Mahalanobis condition, distance determines only which experts enter the set. This differs from \code{maha_e}, which also uses distance to weight logits.

\begin{table}[H]
\centering
\caption{Routing stress test. Values are final accuracy (\%, mean $\pm$
standard deviation over three runs).}
\label{tab:routing_stress}
\begin{tabular}{lcc@{\qquad}cc}
\toprule
& \multicolumn{2}{c}{ImageNet-R} & \multicolumn{2}{c}{ImageNet-A} \\
\cmidrule(lr){2-3}\cmidrule(lr){4-5}
Candidate set & $T=10$ & $T=20$ & $T=10$ & $T=20$ \\
\midrule
Oracle expert & 89.20$\pm$0.18 & 91.37$\pm$0.06 & 76.70$\pm$0.65 & 79.21$\pm$0.51 \\
Oracle-containing & 83.40$\pm$0.11 & 84.96$\pm$0.45 & 68.78$\pm$0.42 & 70.76$\pm$0.33 \\
Entropy top-$k$ & 78.68$\pm$0.25 & 77.10$\pm$0.20 & 63.14$\pm$0.31 & 60.48$\pm$0.47 \\
Mahalanobis top-$k$ & 78.97$\pm$0.15 & 77.55$\pm$0.05 & 63.81$\pm$0.91 & 62.44$\pm$0.47 \\
All experts & 78.76$\pm$0.21 & 76.97$\pm$0.11 & 63.20$\pm$0.21 & 62.57$\pm$0.33 \\
Random-$k$ & 75.92$\pm$0.32 & 73.50$\pm$0.26 & 59.99$\pm$0.49 & 59.38$\pm$0.87 \\
Worst-$k$ & 75.05$\pm$0.32 & 73.12$\pm$0.11 & 60.54$\pm$0.73 & 58.75$\pm$0.61 \\
\bottomrule
\end{tabular}
\end{table}

The restricted sets here contain three experts. The original grid in panel B of Table~\ref{tab:master_results} uses five. On ten-task ImageNet-R, entropy retrieval yields \(78.68\%\) in the stress test and \(77.32\%\) in the original grid. We compare retrieval strategies at a fixed candidate count within each experiment.

\paragraph{Decomposing the gap.}
For each image \(i\), let \(b_i\) be the correctness indicator of the oracle expert minus that of the ensemble. Let \(S\) be the images for which the selected set contains the true task expert. Over \(N\) images, the accuracy difference in percentage points is
\[
 A_{\mathrm{oracle}}-A_{\mathrm{ensemble}}
 = \underbrace{\frac{100}{N}\sum_{i\notin S} b_i}_{\text{expert absent}}
 + \underbrace{\frac{100}{N}\sum_{i\in S} b_i}_{\text{expert present}} .
\]
Both terms use the full test-set denominator. They measure where the gap occurs. They do not predict the gain from changing the router or the ensemble weights.

\begin{table}[H]
\centering
\caption{Expert retrieval and classification. The first two rows give the percentage of images for which the highest-ranked expert belongs to the true task. The remaining rows use \code{lstsq+maha_e} with \(k=5\). Coverage measures inclusion of the true expert. Its mean weight is conditional on inclusion. Gap contributions are in percentage points.}
\label{tab:gap_decomposition}
\resizebox{\textwidth}{!}{%
\begin{tabular}{@{}l*{8}{c}@{}}
\toprule
 & \multicolumn{2}{c}{CIFAR-100} & \multicolumn{2}{c}{CUB-200} & \multicolumn{2}{c}{ImageNet-R} & \multicolumn{2}{c}{ImageNet-A} \\
\cmidrule(lr){2-3}\cmidrule(lr){4-5}\cmidrule(lr){6-7}\cmidrule(lr){8-9}
Measure & $T{=}10$ & $T{=}20$ & $T{=}10$ & $T{=}20$ & $T{=}10$ & $T{=}20$ & $T{=}10$ & $T{=}20$ \\
\midrule
Entropy top-1 (\%) & 88.9 & 86.3 & 75.8 & 70.9 & 69.2 & 63.9 & 48.8 & 40.7 \\
Mahalanobis top-1 (\%) & 90.9 & 87.5 & 82.9 & 79.0 & 78.7 & 75.0 & 62.0 & 54.5 \\
\midrule
Top-5 coverage (\%) & 99.5 & 98.6 & 99.1 & 98.0 & 95.2 & 91.2 & 90.4 & 80.2 \\
Gap, expert absent & 0.2 & 1.0 & 0.3 & 1.0 & 1.8 & 4.2 & 1.2 & 4.4 \\
Gap, expert present & 6.2 & 7.7 & 10.0 & 12.7 & 9.2 & 10.1 & 10.9 & 11.9 \\
Weight if present (\%) & 58.1 & 55.5 & 44.6 & 41.9 & 53.9 & 53.6 & 42.8 & 40.6 \\
\bottomrule
\end{tabular}%
}
\end{table}

Table~\ref{tab:gap_decomposition} shows that on 20-task ImageNet-A, coverage is \(80.2\%\). The true expert receives \(40.6\%\) of the weight on average when selected. The contribution from images where it is present is \(11.9\) points, compared with \(4.4\) where it is absent.

\clearpage
\section{Storage Accounting}
\label{app:storage}

Table~\ref{tab:storage_scaling} describes storage requirements. Memory also depends on data types and temporary allocations.

\begin{table}[H]
\centering
\small
\setlength{\tabcolsep}{3pt}
\caption{Stored state and its growth with the stream. Here $T$ is the number
of tasks, $C$ the number of observed classes, $d$ the feature dimension, and
$r$ the LoRA rank.}
\label{tab:storage_scaling}
\begin{tabularx}{\textwidth}{@{}l>{\raggedright\arraybackslash}X>{\raggedright\arraybackslash}X>{\raggedright\arraybackslash}X@{}}
\toprule
Method & Backbone & Task state & Readout or routing \\
\midrule
\code{lstsq} & One frozen backbone & One rank-\(r\) update per task & \(O(d^2+dC)\) plus routing statistics \\
L2P & Two model instances & Fixed prompt pool & Prompt keys and classifier parameters \\
DualPrompt & Two model instances & Global and expert prompts & Prompt keys and classifier parameters \\
EASE & One frozen backbone & One adapter per task & Class prototypes over adapter-conditioned features \\
CL-LoRA & One frozen backbone & Shared and task-dependent LoRA state & Classifier and method-specific routing state \\
GLAM & One frozen backbone & Bounded set of merged groups & Class statistics used by classifier alignment \\
HiDe-LoRA & Two model instances & Task-specific LoRA branches & Task-inference model and class statistics \\
\bottomrule
\end{tabularx}
\end{table}

For \code{lstsq}, Equation~\ref{eq:analytic_head} uses a \(d\times d\) Gram matrix and a \(d\times C\) cross-product matrix. A \(d\times m\) random projection changes their sizes to \(m\times m\) and \(m\times C\). Going from \(1{,}000\) to \(10{,}000\) features multiplies the number of Gram matrix entries by 100. Mahalanobis routing also stores class means and precision estimates.

\section{Readout Comparisons and Additional Baselines}
\label{app:comparisons}

\subsection{Matched Comparisons of Analytical Heads}

Both panels of Table~\ref{tab:master_results} use \(k=5\). Extra training diagnostics in A changed the random-number sequence, so we pair LoRA readouts by seed and setting only within a panel. The \code{lstsq+maha_e} reference is \(77.92\%\) in A and \(78.12\%\) in B.

\begin{table}[H]
\centering
\caption{Matched results at \(k=5\), \(\tau=1\). The first six rows give three-seed means (\%) with equal weight per setting. Bold marks each column's highest mean. For \code{maha_e}, we also give each setting's standard deviation across the three scores below (divisor 3). Averages of rounded scores can differ from the reported means by \(0.01\) points.}
\setlength{\tabcolsep}{2.6pt}
\label{tab:capacity}
\resizebox{\textwidth}{!}{%
\begin{tabular}{@{}lc*{9}{c}@{}}
\toprule
 & & \multicolumn{2}{c}{CIFAR-100} & \multicolumn{2}{c}{CUB-200} & \multicolumn{2}{c}{ImageNet-R} & \multicolumn{2}{c}{ImageNet-A} & Overall \\
\cmidrule(lr){3-4}\cmidrule(lr){5-6}\cmidrule(lr){7-8}\cmidrule(lr){9-10}\cmidrule(lr){11-11}
Head and rule & Seed & \(T=10\) & \(T=20\) & \(T=10\) & \(T=20\) & \(T=10\) & \(T=20\) & \(T=10\) & \(T=20\) & Avg. (\%) \\
\midrule
\code{ridge-1k+maha_e} & All & \(90.67{\pm}0.16\) & \(89.41{\pm}0.13\) & \(85.44{\pm}0.09\) & \(83.83{\pm}0.23\) & \(77.72{\pm}0.32\) & \(75.67{\pm}0.24\) & \(56.38{\pm}0.57\) & \(52.92{\pm}0.50\) & 76.50 \\
\code{lstsq+maha_e} & All & \(91.24{\pm}0.17\) & \(\mathbf{90.05{\pm}0.08}\) & \(85.94{\pm}0.09\) & \(84.36{\pm}0.27\) & \(78.80{\pm}0.17\) & \(76.56{\pm}0.26\) & \(60.12{\pm}0.42\) & \(56.32{\pm}0.79\) & 77.92 \\
\code{ridge-10k+maha_e} & All & \(\mathbf{91.27{\pm}0.17}\) & \(89.74{\pm}0.10\) & \(\mathbf{87.22{\pm}0.07}\) & \(\mathbf{85.59{\pm}0.50}\) & \(\mathbf{80.67{\pm}0.21}\) & \(\mathbf{78.60{\pm}0.27}\) & \(\mathbf{62.70{\pm}0.41}\) & \(\mathbf{59.38{\pm}0.18}\) & \textbf{79.40} \\
\midrule
\code{ridge-1k+ens_p} & All & 89.58 & 87.98 & 84.35 & 82.00 & 75.23 & 72.68 & 53.80 & 49.41 & 74.38 \\
\code{lstsq+ens_p} & All & 90.51 & 89.45 & 84.44 & 81.58 & 77.40 & 74.83 & 59.02 & 54.14 & 76.42 \\
\code{ridge-10k+ens_p} & All & 90.67 & 88.75 & 86.73 & 84.36 & 80.47 & 78.49 & 62.19 & 58.53 & 78.77 \\
\midrule
\code{ridge-1k+maha_e} & 0 & 90.85 & 89.49 & 85.40 & 83.52 & 77.80 & 75.98 & 56.34 & 53.17 & 76.57 \\
 & 1 & 90.70 & 89.22 & 85.57 & 83.93 & 77.29 & 75.40 & 55.70 & 52.22 & 76.26 \\
 & 2 & 90.45 & 89.51 & 85.36 & 84.05 & 78.05 & 75.63 & 57.10 & 53.36 & 76.69 \\
\midrule
\code{lstsq+maha_e} & 0 & 91.40 & 90.16 & 85.93 & 84.29 & 79.02 & 76.92 & 59.76 & 57.41 & 78.11 \\
 & 1 & 91.32 & 89.99 & 86.05 & 84.07 & 78.61 & 76.32 & 59.89 & 55.58 & 77.73 \\
 & 2 & 91.01 & 89.99 & 85.83 & 84.71 & 78.76 & 76.46 & 60.71 & 55.96 & 77.93 \\
\midrule
\code{ridge-10k+maha_e} & 0 & 91.25 & 89.80 & 87.23 & 85.12 & 80.75 & 78.95 & 62.17 & 59.51 & 79.35 \\
 & 1 & 91.48 & 89.60 & 87.30 & 85.36 & 80.38 & 78.28 & 63.18 & 59.51 & 79.39 \\
 & 2 & 91.07 & 89.83 & 87.14 & 86.28 & 80.88 & 78.58 & 62.74 & 59.13 & 79.45 \\
\bottomrule
\end{tabular}%
}
\end{table}

Across the 24 matched pairs, \code{ridge-10k} gains \(1.47\) points over \code{lstsq} with \code{maha_e} and \(2.35\) with \code{ens_p}. With \code{maha_e}, all four losses occur on CIFAR-100.

\clearpage
\subsection{Runs for the Original RanPAC Comparison}

Table~\ref{tab:ranpac_runs} reports the runs behind the two highest overall means in panel B of Table~\ref{tab:master_results}. RanPAC uses a different class-order sampler, so we compare the methods without pairing runs. We treat the eight settings as fixed.

The \(95\%\) interval for the mean difference can be reproduced from the scores below. For each method and setting, the bootstrap assigns equal probability to each of the three observed scores on each of three independent draws with replacement. Convolving the discrete distributions gives the exact bootstrap distribution of the equally weighted mean difference for the printed scores. The \(2.5\)th and \(97.5\)th percentiles round to \(1.01\) and \(1.47\) percentage points.

\begin{table}[H]
\centering
\caption{Individual final accuracies (\%) in the original comparison. The last column gives the mean difference in percentage points, subtracting RanPAC. Triples list the three runs for each method without pairing them across methods. Rounding can affect the last decimal.}
\label{tab:ranpac_runs}
\small
\begin{tabular}{@{}lrccr@{}}
\toprule
Dataset & \(T\) & \code{lstsq+maha_e} & RanPAC & Difference \\
\midrule
CIFAR-100 & 10 & 91.50 / 91.40 / 91.28 & 91.70 / 91.50 / 91.22 & $-0.08$ \\
CIFAR-100 & 20 & 90.23 / 90.52 / 89.46 & 90.27 / 90.36 / 89.32 & $+0.09$ \\
CUB-200 & 10 & 85.54 / 86.28 / 86.30 & 88.71 / 89.26 / 89.06 & $-2.97$ \\
CUB-200 & 20 & 83.72 / 83.72 / 84.21 & 87.83 / 88.94 / 87.88 & $-4.33$ \\
ImageNet-R & 10 & 78.59 / 78.77 / 78.63 & 76.92 / 75.98 / 74.68 & $+2.80$ \\
ImageNet-R & 20 & 76.13 / 75.96 / 76.57 & 71.36 / 71.21 / 70.50 & $+5.20$ \\
ImageNet-A & 10 & 61.98 / 61.15 / 60.65 & 54.69 / 54.56 / 55.51 & $+6.34$ \\
ImageNet-A & 20 & 57.67 / 57.10 / 57.54 & 54.31 / 54.63 / 54.75 & $+2.87$ \\
\bottomrule
\end{tabular}
\end{table}

For RanPAC on 20-task ImageNet-A, seed 1 diverged numerically. The reported runs for this setting use seeds 0, 2, and 3.

\subsection{Additional Baselines}

We also evaluate CODA-Prompt, HiDe-Prompt, and SLCA with the same ImageNet-21K backbone, data splits, and three seeds. For small ImageNet-A tasks, the CODA-Prompt loader retains the final incomplete batch when a task has fewer samples than one batch. For HiDe-Prompt we cap the number of \(k\)-means centroids at the available sample count.

\begin{table}[H]
\centering
\caption{Additional baselines, final accuracy (\%, mean \(\pm\) standard deviation). Dashes indicate unavailable results. We give an overall mean only when all eight settings are available.}
\label{tab:additional}
\small
\begin{tabular}{@{}lrccc@{}}
\toprule
Dataset & \(T\) & CODA-Prompt & HiDe-Prompt & SLCA \\
\midrule
CIFAR-100 & 10 & $86.60{\pm}0.33$ & $93.24{\pm}0.27$ & $89.41{\pm}0.17$ \\
CIFAR-100 & 20 & $80.78{\pm}0.92$ & $92.87{\pm}0.11$ & $87.57{\pm}0.25$ \\
CUB-200 & 10 & $77.68{\pm}1.67$ & $84.11{\pm}0.14$ & $86.24{\pm}0.27$ \\
CUB-200 & 20 & $70.23{\pm}1.02$ & $84.38{\pm}0.13$ & $83.78{\pm}0.22$ \\
ImageNet-R & 10 & $71.62{\pm}0.05$ & $77.70{\pm}0.16$ & $79.19{\pm}0.45$ \\
ImageNet-R & 20 & $67.11{\pm}0.05$ & $78.45{\pm}0.31$ & $77.82{\pm}0.24$ \\
ImageNet-A & 10 & $49.92{\pm}0.25$ & $47.94{\pm}0.39$ & -- \\
ImageNet-A & 20 & $40.75{\pm}0.49$ & $47.55{\pm}0.26$ & -- \\
\midrule
Mean &  & 68.08 & 75.78 & -- \\
\bottomrule
\end{tabular}
\end{table}

HiDe-Prompt outperforms all rows of Table~\ref{tab:master_results} on both CIFAR-100 streams. SLCA reaches \(79.19\%\) and \(77.82\%\) on ImageNet-R, exceeding the original \code{lstsq+maha_e} results there.

\clearpage
\section{Readout Comparisons on Two Expert Sets}
\label{app:cross_method}

Table~\ref{tab:common_grid} summarizes the comparison of 18 configurations on independent LoRA experts and EASE adapters using the same backbone, data splits, and task streams. We average each head across six rules and each rule across three heads. This comparison uses the \(1{,}000\)-feature ridge head. Table~\ref{tab:transfer_deltas} addresses a separate question, the change from each method's native readout.

\begin{table}[H]
\centering
\caption{Mean final accuracy (\%) over eight settings and three seeds. The upper block reports all three head means. The lower block reports four of the six rule means.}
\label{tab:common_grid}
\small
\begin{tabular}{@{}lcc@{}}
\toprule
Head or rule & Independent LoRA & EASE \\
\midrule
\code{lstsq} & 75.6 & 75.3 \\
\code{ridge-1k} & 74.0 & 74.0 \\
NCM & 67.9 & 70.4 \\
\midrule
Mahalanobis logit ensemble & 76.7 & 75.3 \\
Voting & 72.2 & 75.1 \\
Probability ensemble & 72.5 & 74.4 \\
Entropy selection & 66.1 & 68.6 \\
\bottomrule
\end{tabular}
\end{table}

On EASE, \code{lstsq+maha_e} achieves the highest accuracy among the shared configurations on both CIFAR-100 streams. Its largest deficit to the best configuration across the eight settings is \(1.1\) points. The average deficit is \(0.33\) points.

\section{Inference Under a Forward-Pass Budget}
\label{app:budget}

The restricted policy first extracts a feature with the frozen backbone. It ranks tasks by Mahalanobis distance to their stored class statistics and evaluates only the top \(k\) experts. The resulting probabilities are combined with entropy-derived weights. This requires \(1+k\) backbone passes per image. The full scan evaluates all \(T\) experts to select and weight five of them with \code{maha_e}. Both policies use \code{lstsq}.

\begin{table}[H]
\centering
\caption{Final accuracy (\%, mean over three seeds) by number of forward passes per image. The frozen-only row uses no expert. The full scan is the \code{lstsq+maha_e} reference from Table~\ref{tab:capacity}.}
\label{tab:budget}
\resizebox{\textwidth}{!}{%
\begin{tabular}{@{}l*{9}{c}@{}}
\toprule
 & \multicolumn{2}{c}{CIFAR-100} & \multicolumn{2}{c}{CUB-200} & \multicolumn{2}{c}{ImageNet-R} & \multicolumn{2}{c}{ImageNet-A} & \\
\cmidrule(lr){2-3}\cmidrule(lr){4-5}\cmidrule(lr){6-7}\cmidrule(lr){8-9}
Passes and policy & $T{=}10$ & $T{=}20$ & $T{=}10$ & $T{=}20$ & $T{=}10$ & $T{=}20$ & $T{=}10$ & $T{=}20$ & Mean \\
\midrule
1, frozen only & 81.99 & 76.83 & 71.82 & 70.47 & 67.07 & 64.01 & 47.78 & 45.31 & 65.66 \\
2, top-1 & 82.46 & 76.83 & 75.71 & 69.73 & 68.22 & 65.00 & 50.40 & 48.50 & 67.11 \\
3, top-2 & 88.54 & 83.86 & 82.37 & 78.36 & 74.15 & 70.56 & 56.57 & 52.87 & 73.41 \\
4, top-3 & 89.90 & 86.83 & 84.02 & 80.91 & 76.10 & 72.32 & 57.94 & 53.65 & 75.21 \\
6, top-5 & 90.30 & 88.40 & 84.60 & 82.36 & 76.99 & 73.64 & 58.70 & 54.82 & 76.23 \\
\midrule
\(T\), full scan & 91.24 & 90.05 & 85.94 & 84.36 & 78.80 & 76.56 & 60.12 & 56.32 & 77.92 \\
\bottomrule
\end{tabular}%
}
\end{table}

The frozen router in Table~\ref{tab:budget} retrieves the true task expert for \(58.7\%\), \(82.0\%\), and \(89.3\%\) of images on average at \(k=1,3,5\), respectively. Increasing the budget from four to six passes raises mean accuracy from \(75.21\%\) to \(76.23\%\). The difference from the full scan also reflects the change in routing features and combination rule.

\end{document}